%% file: main.tex
\documentclass[10pt,twocolumn,letterpaper]{article}

\usepackage[pagenumbers]{paper}

\input{preamble}

\definecolor{linkblue}{rgb}{0.21,0.49,0.74}
\usepackage[pagebackref,breaklinks,colorlinks,allcolors=linkblue]{hyperref}

\title{AnchorPoser: Real-Time Avatar Video from Noisy Wearables via Physics-Grounded Denoising and Room-Anchored Pose}

\author{Tarik Reza Toha \quad Gengwei Zhang \quad Zhenyu Wang \quad Tianlong Chen \quad Shahriar Nirjon\\
University of North Carolina at Chapel Hill\\
}

\begin{document}
\maketitle
\input{figures/teaser}
\input{sec/0_abstract}    
\input{sec/1_intro}
\input{sec/3_method}

\input{sec/4_experiments}
{
    \small
    \bibliographystyle{ieeenat_fullname}
    \bibliography{main}
}

\input{sec/5_suppl}

\end{document}

%% file: preamble.tex
\usepackage{cuted} %

\usepackage{currfile} %

\usepackage{caption} %
\usepackage{subcaption} %

\newcommand{\TODO}[1]{\textbf{\color{red}[TODO: #1]}}
\renewcommand{\TODO}[1]{}

\usepackage{colortbl}
\usepackage{multirow}
\usepackage{pifont}
\newcommand{\cmark}{\ding{51}}
\newcommand{\xmark}{\ding{55}}
\makeatletter
\renewcommand\paragraph{\@startsection{paragraph}{4}{\z@}{1.2ex \@plus .5ex \@minus .2ex}{-1em}{\normalfont\normalsize\bfseries}}
\makeatother
\AtBeginDocument{%
  \setlength{\abovedisplayskip}{6pt plus 2pt minus 2pt}%
  \setlength{\belowdisplayskip}{6pt plus 2pt minus 2pt}%
  \setlength{\abovedisplayshortskip}{3pt plus 2pt}%
  \setlength{\belowdisplayshortskip}{3pt plus 2pt}}
\renewcommand{\dbltopfraction}{0.9}

%% file: figures/teaser.tex
\begin{strip}
\centering
\vspace{-2.6em}
\includegraphics[width=\linewidth,trim=0 2pt 0 15pt,clip]{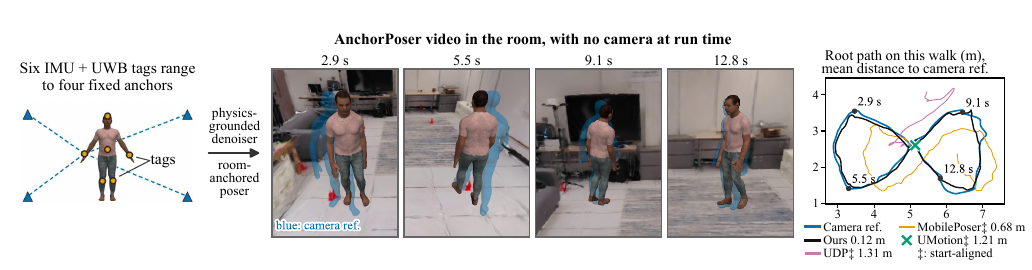}
\captionsetup{hypcap=false}
\captionof{figure}{AnchorPoser turns the readings of six IMU and UWB tags ranging to four fixed anchors (left) into real-time avatar video of the person in their own room, with no camera at run time. Denoising each tag within the sensor physics and placing the body around the waist tag's track keep the avatar with the person (middle; blue: camera reference) and its path on theirs (right).}
\captionsetup{hypcap=true}
\label{fig:\currfilebase}%
\vspace{-0.8em}
\end{strip}

%% file: sec/0_abstract.tex
\begin{abstract}
Video is the most direct record of human activity, but cameras are often unwelcome in private spaces.
We ask whether wearable sensors can produce video of a person in their own room with no camera at run time.
Existing wearable methods either drift or cannot place the person in the room.
We present AnchorPoser, which reads six body-worn tags, each recording inertial (IMU) motion and distances to fixed ultra-wideband (UWB) anchors.
A physics-grounded denoiser keeps the sensor physics and corrects each tag's readings with a predicted uncertainty, and a per-tag tracker combines the corrected distances with the IMU's motion.
A recurrent network then predicts the full-body pose and places the body around the waist tag's track, and the pose drives a 3D Gaussian avatar in a scan of the room.
We collect W2V, a dataset of 264 sessions (1.6\,h) from 13 subjects with wearable sensors, RGB-D video and a 3D scan of the room.
AnchorPoser places the body 7.6\,cm from the reference on W2V, against 11.6\,cm for the best baseline, and processes each 30\,Hz tick in 27.5\,ms.
It has the lowest placement and body--floor contact error on W2V and three public datasets with simulated anchors, and the lowest pose error in most cases.
Its avatar matches the person in the real camera as closely as a render of the reference does.
As the avatar shows none of the wearer's appearance, such video could support home rehabilitation and elder care.
\end{abstract}

%% file: sec/1_intro.tex
\section{Introduction}
\label{sec:introduction}

Models for pose estimation, action recognition and video understanding already work on video~\cite{feichtenhofer2020x3d,tong2022videomae,xu2022vitpose}.
Yet a camera that watches a person all day is often unwelcome at home, and it sees only what is in its view.
Body-worn sensors move with the person and record motion without recording appearance, but their raw signals~\cite{hollidt2026udp,xu2024mobileposer,yi2021transpose} are hard for people to read and cannot be fed to video tools.
We therefore ask \textbf{whether wearable sensors can produce video of a person in their own room, with no camera at run time}.
Such video could support rehabilitation or elder care, showing the person as an avatar that carries none of their appearance.

Prior work covers parts of this goal, but most of it does not produce video placed by sensor measurements.
Methods with a few IMUs~\cite{mollyn2023imuposer,xu2024mobileposer,yi2021transpose,yi2022pip} estimate the full-body pose, but get the body's position by adding up measured motion, which drifts, so their avatar walks away from the person.
Methods that add UWB~\cite{armani2024uip,hollidt2026udp,liu2025umotion,xue2025gip} measure distances between body-worn tags, which tell the body's shape but not where it stands, so they cannot place the person in the room either.
Video generators~\cite{hu2024animateanyone,niu2026anicrafter,shao2024human4dit} create realistic people from a pose sequence, but nothing in their frames comes from measurements.
Video of a person in their own room therefore needs the pose and the position in the room at every frame, from measurements that are noisy: the body blocks UWB signals and biases the distances, a tag can report wrong distances, and a sensor shifts on the body as the person moves.
Pose and position must also be estimated fast enough for a live stream.

Fixed anchors solve placement.
Distances to anchors at known positions locate each tag in the room without drift, and a 3D scan of the room in the same coordinates lets the avatar appear where the person is.
UWB2Video~\cite{toha2026uwb2video} showed this with UWB alone, but it estimates each frame separately and guesses the full pose from six tag positions with a learned body model, so its avatar can jitter, tilt or turn around from one frame to the next.
We instead let the measurements decide the body's motion: we correct each tag's distances and motion readings within the sensor physics and combine them over time, so the IMUs give the pose and UWB places it in the room.
This matters for video, because a viewer understands an activity from smooth motion that follows the person.

Two observations shape our design.
First, each tag's noise has its own pattern, because it comes from how the tag sits on the body~\cite{zuo2025tic} and from which of its links the body blocks~\cite{liu2025umotion}.
We can therefore keep the sensor physics, learn small corrections to each tag's readings, and predict how much to trust them~\cite{seitzer2022pitfalls}.
Second, positions from the anchors do not drift but are noisy and sometimes missing, so a tracker for each tag can combine them with the IMU's motion.

\begin{figure*}[t]
  \centering
  \begin{subfigure}{\linewidth}
    \includegraphics[width=\linewidth]{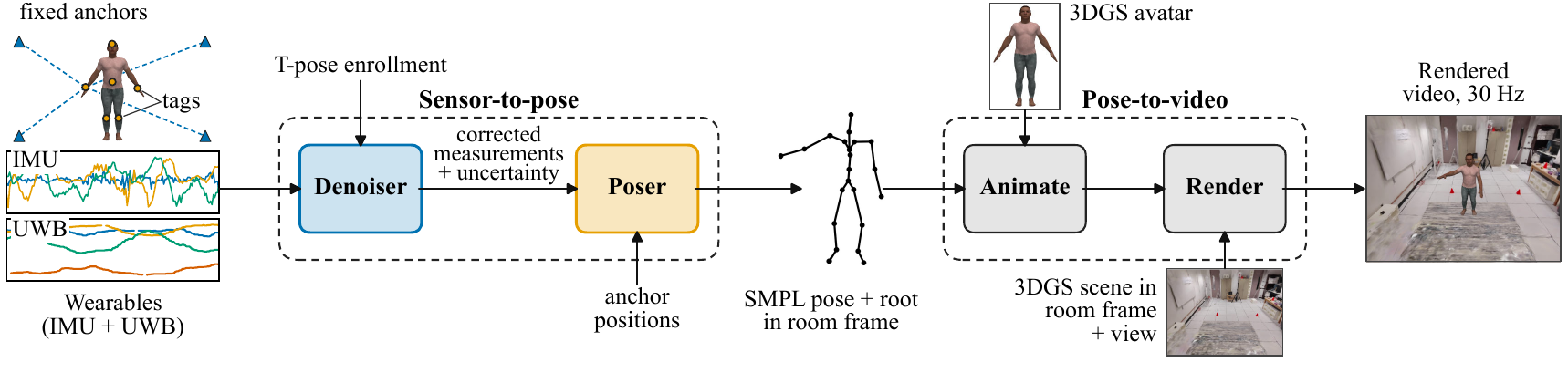}\par
    \vspace{-12pt}%
    \caption{Overview of our proposed approach}
  \end{subfigure}\\[2pt]
  \begin{subfigure}[b]{0.492\linewidth}
    \includegraphics[width=\linewidth]{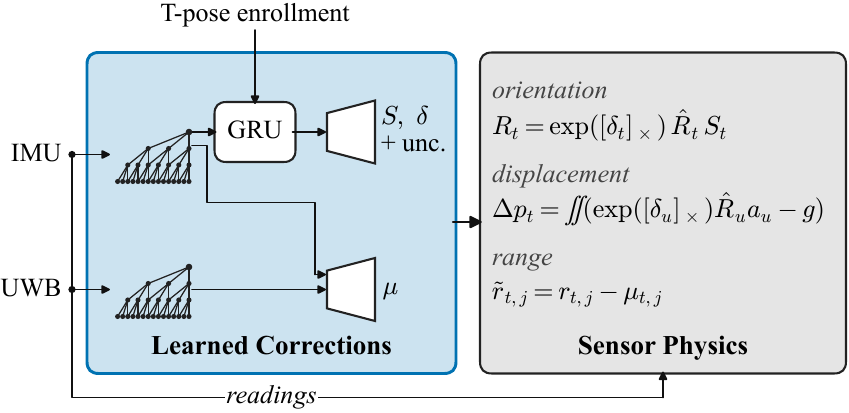}
    \caption{Physics-grounded denoiser, per tag}
  \end{subfigure}\hfill
  \begin{subfigure}[b]{0.503\linewidth}
    \includegraphics[width=\linewidth]{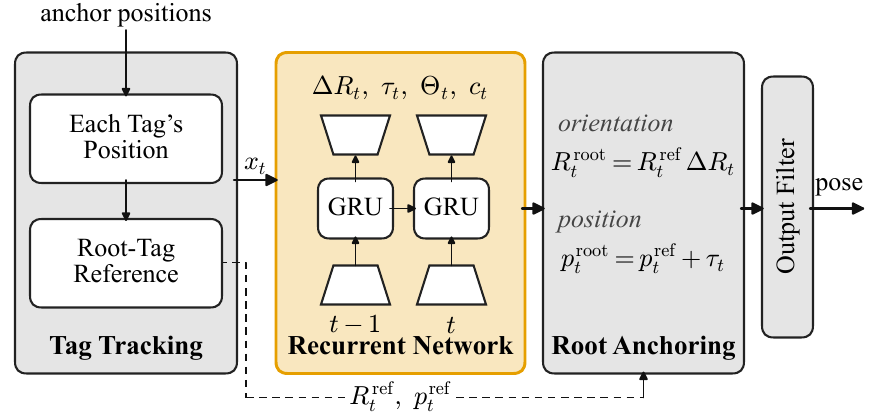}
    \caption{Room-anchored poser}
  \end{subfigure}
  \caption{AnchorPoser. (a) Sensor-to-pose estimates the pose in the room from denoised tag readings, and pose-to-video renders it in the scanned room (\cref{sec:video}). (b) Causal networks supply mounting and corrections to the sensor physics, and uncertainties to the tracker and poser (\cref{sec:denoiser}). (c) A per-tag tracker combines distances with IMU motion, trusting each tag by the denoiser's uncertainties, and a recurrent network predicts the joints and places the body around the waist tag's track (\cref{sec:poser}).}
  \label{fig:pipeline}
\end{figure*}

We build AnchorPoser (\cref{fig:pipeline}) on these observations: \textbf{the measurements and sensor physics give each tag's readings and the body's position, and the networks learn only corrections to them}.
A per-tag denoiser corrects each tag's orientation, motion and distances and predicts how uncertain its IMU readings are.
A per-tag tracker combines the corrected distances with the IMU's motion, and a recurrent network predicts the full-body pose, placing the body around the waist tag's track instead of adding up predicted steps~\cite{yi2021transpose,yi2022pip}.
We render a 3D Gaussian avatar driven by the pose in the scanned room, so every frame shows the estimated pose at the measured position.

To measure wearable-to-video, we collect W2V, a dataset of 264 sessions (1.6\,h) from 13 subjects with wearable IMU and UWB, RGB-D video and a 3D scan of the room.
We compare with an IMU-only method, two UWB+IMU methods and a UWB-only method.
On W2V, AnchorPoser places the body closest to the person, 7.6\,cm from the reference against 11.6\,cm for the next best method, while the IMU-based methods cannot place it in the room at all.
It also has the lowest pose error, keeps up with a replayed 30\,Hz stream, and its avatar matches the person in the real camera as closely as a render of the reference does.
Removing UWB, the denoiser or the root track makes placement clearly worse.
On unseen subjects and anchor layouts, it keeps the lowest placement error everywhere and the lowest pose error in nearly every case (\cref{sec:experiments}).

In this paper, we make the following contributions:

\begin{itemize}
  \item AnchorPoser, a wearable-to-video framework that estimates motion from the history of IMU readings and anchor distances and renders avatar video in the scanned room, causally at 30\,Hz (\cref{sec:method}).
  \item Two principled components: a denoiser that keeps the sensor physics and learns per-tag corrections only where a worn tag breaks it, with uncertainties that tell the tracker how much to trust each tag, and a poser that places the body around the waist tag's measured track instead of adding up predicted steps (\cref{sec:denoiser,sec:poser}).
  \item W2V, a dataset with wearable IMU and UWB, RGB-D video and a 3D scan of the room, and an evaluation on it and on three public benchmarks with simulated anchors, where AnchorPoser has the lowest placement error on every dataset and the lowest pose error in most cases (\cref{sec:experiments}).
\end{itemize}

\section{Related Work}
\label{sec:related}

\paragraph{Wearable Sensing.}
UWB distances between body-worn tags do not drift, unlike IMU motion added up over time.
UIP~\cite{armani2024uip} and GIP~\cite{xue2025gip} feed them with IMU data to learned models, UMotion~\cite{liu2025umotion} combines them in an uncertainty-aware Kalman filter, and UDP~\cite{hollidt2026udp} uses them to guide a diffusion model.
These distances are measured between the wearer's own tags, so they cannot place the body in the room; we therefore also measure each tag's distance to fixed anchors.
TIC~\cite{zuo2025tic} estimates how each IMU sits on the body, and its drift, from IMU data alone.
Our denoiser instead keeps the sensor physics, learns corrections from measured targets rather than poses, and tells the tracker how much to trust each tag.

\paragraph{Video Rendering.}
Diffusion models animate a reference image with a pose sequence~\cite{hu2024animateanyone,niu2026anicrafter,shao2024human4dit,xu2025hypermotionx}, and motion transfer copies motion from a driving video~\cite{tao2022dam,yatim2024spacetime}.
Their frames are sampled, so neither the motion nor the position they show comes from measurements, and physical realism remains hard~\cite{gu2026phyworldbench}.
They are also too slow for a live stream: even distilled video models~\cite{wan2025wan,yuan2026helios} fall short of 30\,Hz.
Camera-based methods recover human motion in world coordinates~\cite{shen2024gvhmr}, but they need a camera at run time, so we use them only for reference poses.
Gaussian avatars driven by a body model~\cite{kocabas2024hugs,shao2024splattingavatar} and Gaussian scans of rooms~\cite{kerbl20233dgs,liu2025vggtx} render 3D content, so an estimated pose and position control the video, as in our method.

%% file: sec/3_method.tex
\section{Method}
\label{sec:method}

AnchorPoser estimates a person's pose and position in the room in real time from six body-worn tags and renders them as video (\cref{fig:pipeline}).
Sensor-to-pose faces two problems: each tag's readings have errors that follow a pattern, and the distances to the anchors, the only readings that fix where the person is, are noisy and sometimes missing.
The Physics-Grounded Denoiser (\cref{sec:denoiser}) corrects each tag's readings within the sensor physics and predicts how much to trust its motion readings.
The Room-Anchored Poser (\cref{sec:poser}) places the body around the waist tag's track instead of adding up motion, so it does not drift.
Pose-to-video (\cref{sec:video}) renders an avatar in a scan of the room with 3D Gaussians~\cite{kerbl20233dgs}.

\subsection{Problem Setup}
\label{sec:formulation}

At each tick $t$, we estimate the person's SMPL~\cite{loper2015smpl} joint rotations $\Theta_t$ and the root (pelvis) orientation $R^{\mathrm{root}}_t$ and position $p^{\mathrm{root}}_t$ in the room.
A causal estimator $f$ computes them from the readings $\mathcal{X}_{\le t}$ of six body-worn tags up to that tick, the anchor positions $\mathcal{L}$ and the subject's enrollment $\mathcal{E}$:
\begin{equation}
(\Theta_t,\, R^{\mathrm{root}}_t,\, p^{\mathrm{root}}_t) = f(\mathcal{X}_{\le t};\, \mathcal{L}, \mathcal{E}).
\label{eq:problem}
\end{equation}
We assume a room with four non-coplanar fixed UWB anchors at known positions $\mathcal{L}$, the fewest that fix a 3D position without ambiguity.
We also assume a scene reconstruction registered to the anchors and an enrollment $\mathcal{E}$ of the subject's height, gender and T-pose, all measured once at setup.
We express positions and orientations in the room frame defined by the anchors.

Each tag provides a fused orientation, sensor-frame specific force $a_t$ (including gravity), gyroscope and magnetometer readings, and ranges to the anchors $j$ at every tick.
Calibration gives the sensor-to-room orientation $\hat{R}_t$ and the bias-corrected ranges $r_{t,j}$.
A camera-based reference pose derived from GVHMR~\cite{shen2024gvhmr} supplies training targets and validation scores, never inputs.

\subsection{Physics-Grounded Denoiser}
\label{sec:denoiser}

Each tag's errors follow a pattern: the sensor's mounting on the body changes from one wearing to the next, and the body lengthens the ranges it blocks.
A network that learns orientation, displacement and range directly from the raw readings must relearn the sensor physics, and in our experiments it loses the heading (\cref{sec:ablation}).
The denoiser instead keeps the sensor physics and learns corrections only where a worn tag breaks its assumptions, one tag at a time, so its outputs remain measurements that the tracker can weight (\cref{fig:pipeline}b).

\paragraph{Learned Corrections.}
For tag $k$, causal networks shared across tags read its IMU history $\mathcal{I}_{\le t}$ and range history $r_{\le t}$, together with its T-pose mounting $S^{\mathrm{T}}$ from enrollment.
They predict the mounting $S_t$, an orientation correction $\delta_t$, a range correction $\mu_{t,j}$ for each anchor $j$, and the uncertainties $\sigma_{S,t}$, $\sigma_{R,t}$ and $\sigma_{\Delta p,t}$:
\begin{equation}
(S_t, \delta_t, \mu_{t,j}, \sigma_{S,t}, \sigma_{R,t}, \sigma_{\Delta p,t}) = f_\theta(\mathcal{I}_{\le t}, r_{\le t}, S^{\mathrm{T}}, k).
\label{eq:corrections}
\end{equation}
A recurrent network (GRU) gives the mounting, because it stays fixed within a wearing.
The other outputs change at every tick, and the range correction also reads the IMU, because the tag's motion decides whether the body blocks a link.

\paragraph{Sensor Physics.}
The sensor physics applies these corrections over a window $T$ to give the segment orientation $R_t$, the displacement $\Delta p_t$ over the window and the corrected range $\tilde{r}_{t,j}$, with gravity $g$ and the skew-symmetric matrix $[\cdot]_\times$:
\begin{equation}
\begin{aligned}
R_t &= \exp([\delta_t]_\times)\,\hat{R}_t\,S_t, \\
\Delta p_t &= \int_{t-T}^{t}\!\int_{t-T}^{s} \big(\exp([\delta_u]_\times)\,\hat{R}_u\,a_u - g\big)\,du\,ds, \\
\tilde{r}_{t,j} &= r_{t,j} - \mu_{t,j}.
\end{aligned}
\label{eq:denoiser}
\end{equation}
Each line is a standard sensor model, and the learned terms fix only the assumption that a worn tag breaks: the orientation assumes a sensor fixed rigidly to the body, the displacement~\cite{forster2017preintegration} assumes a correct orientation, and the range assumes a clear line of sight to the anchor (\cref{sec:supp-derivation}).

\paragraph{Uncertainty.}
A Kalman filter needs a noise variance for every measurement.
The tracker and the poser weight each measurement by its variance, which the networks predict for orientation and displacement (\cref{eq:corrections}).
For ranges, with $p^{*}_t$ the tag's reference position and $\ell_j$ the position of anchor $j$, each tag $k$ has one fixed variance, the mean squared error of its corrected ranges in training, $\sigma^2_{r,k} = \operatorname{mean}_{t,j}\big(\tilde{r}_{t,j} - \|p^{*}_t - \ell_j\|\big)^2$.
The tracker uses $\sigma_{\Delta p,t}$ and $\sigma_{r,k}$, and the poser uses $\sigma_{R,t}$ and $\sigma_{\Delta p,t}$.

\paragraph{Supervision.}
We supervise the denoiser with measurement targets from the reference pose, not with a pose loss, so its outputs stay measurements.
For the mounting, orientation, displacement and range residuals $e_x$, it minimizes the Gaussian negative log-likelihood~\cite{kendall2017uncertainties,seitzer2022pitfalls} $\sum_x \tfrac{1}{2}\|e_x/\sigma_x\|^2 + \log\sigma_x$, which also trains each $\sigma_x$.

\subsection{Room-Anchored Poser}
\label{sec:poser}

\begin{table*}[t]
  \centering
  \caption{Pose accuracy and speed. IMUPoser-, UIP- and GIP-anchor: public datasets with simulated anchors and motion capture. W2V: real anchors, camera reference. UDP and UMotion get inter-sensor distances by multilateration of the same ranges. MPJPE: root-aligned joint position error. SIP: hip-and-shoulder angle error. Time/tick: with rendering and, on W2V, the denoiser (30\,Hz allows 33.3\,ms). Latency: 90th-percentile delay. Bold/underlined: best/second best.}
  \label{tab:pose}
  \footnotesize\setlength{\tabcolsep}{8.9pt}  %
\begin{tabular}{lllrrrrr}
  \toprule
  Dataset & Model & Sensor & MPJPE (cm)$\downarrow$ & SIP ($^\circ$)$\downarrow$ & Jitter (km/s$^3$)$\downarrow$ & Time/tick (ms)$\downarrow$ & Latency (s)$\downarrow$ \\
  \midrule
   & MobilePoser & IMU-only & \underline{6.1} & \underline{13.3} & 0.10 & \textbf{18.9} & \underline{0.19}  \\
   & UMotion & UWB+IMU & 10.7 & 22.1 & \underline{0.05} & 40.1 & 10.00  \\
   & UDP & UWB+IMU & 8.2 & 17.5 & 0.15 & 28.3 & 3.60  \\
   & UWB2Video & UWB-only & 9.6 & 18.9 & 1.58 & 20.5 & \textbf{0.03}  \\
  \multirow{-5}{*}{\begin{tabular}[c]{@{}l@{}}IMUPoser-\\anchor\end{tabular}} & \textbf{AnchorPoser (ours)} & UWB+IMU & \textbf{5.7} & \textbf{13.2} & \textbf{0.04} & \underline{19.1} & \textbf{0.03}  \\
  \midrule
   & MobilePoser & IMU-only & \underline{11.5} & \underline{23.9} & \textbf{0.04} & 19.8 & 0.19  \\
   & UMotion & UWB+IMU & 13.6 & 31.1 & \textbf{0.04} & 39.4 & 40.45  \\
   & UDP & UWB+IMU & 13.2 & 28.8 & \underline{0.18} & 27.2 & 3.64  \\
   & UWB2Video & UWB-only & 12.4 & 24.3 & 1.78 & \underline{19.4} & \underline{0.03}  \\
  \multirow{-5}{*}{\begin{tabular}[c]{@{}l@{}}UIP-\\anchor\end{tabular}} & \textbf{AnchorPoser (ours)} & UWB+IMU & \textbf{9.5} & \textbf{20.0} & \textbf{0.04} & \textbf{16.8} & \textbf{0.02}  \\
  \midrule
   & MobilePoser & IMU-only & \textbf{7.0} & \textbf{16.1} & 0.09 & \underline{19.4} & 0.19  \\
   & UMotion & UWB+IMU & 10.4 & 28.9 & \underline{0.06} & 38.8 & 4.71  \\
   & UDP & UWB+IMU & 8.9 & 20.3 & 0.09 & 26.6 & 3.60  \\
   & UWB2Video & UWB-only & 8.6 & 18.1 & 0.75 & 19.9 & \underline{0.03}  \\
  \multirow{-5}{*}{\begin{tabular}[c]{@{}l@{}}GIP-\\anchor\end{tabular}} & \textbf{AnchorPoser (ours)} & UWB+IMU & \underline{7.4} & \underline{16.4} & \textbf{0.05} & \textbf{16.1} & \textbf{0.02}  \\
  \midrule
   & MobilePoser & IMU-only & \underline{7.0} & \underline{13.2} & 0.12 & \underline{19.6} & 0.19  \\
   & UMotion & UWB+IMU & 9.9 & 20.0 & 0.09 & 40.9 & 5.29  \\
   & UDP & UWB+IMU & 11.8 & 23.4 & \underline{0.06} & 28.0 & 3.66  \\
   & UWB2Video & UWB-only & 8.2 & 15.3 & 0.73 & \textbf{18.7} & \textbf{0.06}  \\
  \multirow{-5}{*}{W2V} & \textbf{AnchorPoser (ours)} & UWB+IMU & \textbf{6.1} & \textbf{12.2} & \textbf{0.04} & 27.5 & \underline{0.07}  \\
  \bottomrule
  \end{tabular}
\end{table*}

Placing the person requires a root that stays tied to the room.
Sparse inertial posers add up a predicted root velocity~\cite{yi2021transpose,yi2022pip}, which drifts without a fixed origin, and solving each tick's ranges for a position is noisy and breaks when a tag reports faulty ranges.
The poser instead tracks each tag in the room and predicts the root as a residual around the waist tag's track (\cref{fig:pipeline}c).

\paragraph{Tag Tracking.}
An extended Kalman filter per tag, as in UWB localization~\cite{dwek2020uwb}, predicts the tag's position $p$ from its inertial motion and corrects it with each range.
The denoiser sets the filter's noise, so each measurement is weighted by its predicted confidence: the displacement variance gives the motion noise density $q_t$~\cite{barshalom2001estimation}, and each corrected range carries the tag's range variance:
\begin{equation}
q_t = 3\,\sigma^2_{\Delta p,t}/T^3, \qquad \tilde{r}_{t,j} \sim \mathcal{N}\big(\|p - \ell_j\|,\, \sigma^2_{r,k}\big).
\label{eq:tracker}
\end{equation}
The root tag, worn at the waist, supplies the reference: its denoised segment orientation $R_t$ (\cref{eq:denoiser}), held at its last value while IMU samples are missing, $R^{\mathrm{ref}}_t$, and its tracked position $p^{\mathrm{ref}}_t$ (\cref{sec:supp-derivation}).

\begin{figure}[t]
  \centering
  \captionsetup[sub]{skip=1pt}%
  \begin{subfigure}[b]{0.415\linewidth}
    \includegraphics[width=\linewidth]{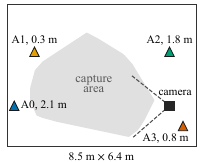}
    \caption{Room, top view}
  \end{subfigure}\hfill
  \begin{subfigure}[b]{0.207\linewidth}
    \includegraphics[width=\linewidth]{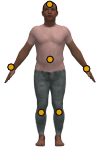}
    \caption{Six tags}
  \end{subfigure}\hfill
  \begin{subfigure}[b]{0.37\linewidth}
    \includegraphics[width=\linewidth]{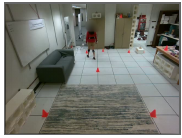}
    \caption{Camera frame}
  \end{subfigure}\\[0pt]
  \begin{subfigure}[b]{0.61\linewidth}
    \includegraphics[width=\linewidth]{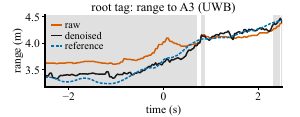}
    \caption{Range during body blocking}
  \end{subfigure}\hfill
  \begin{subfigure}[b]{0.37\linewidth}
    \includegraphics[width=\linewidth]{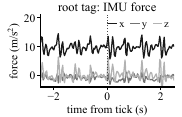}
    \caption{IMU around the tick}
  \end{subfigure}
  \caption{W2V capture setup: 264 sessions, 13 subjects, 1.6\,h. (a) Four fixed UWB anchors, the RGB-D camera and the area where the reference pose was observed. (b) Six IMU and UWB tags. (c) One tick's camera frame, used only for the reference pose. (d) Range to A3 in another test session, with body-blocked ticks shaded. (e) IMU readings around the tick in (c).}
  \label{fig:w2v}
\end{figure}

\paragraph{Recurrent Network.}
Most joints carry no sensor, so one tick leaves the pose ambiguous, and a recurrent network carries its state across ticks.
The input $x_t$ holds each tag's denoised measurements and tracked position relative to $p^{\mathrm{ref}}_t$, with their uncertainties, plus the anchor positions, height and gender, so ranges reach the network only through the tracks.
An encoder $E$, a gated recurrent unit~\cite{cho2014gru} with state $h_t$ and a decoder $D$ predict a root rotation correction $\Delta R_t$, a room-frame root offset $\tau_t$, the joint rotations $\Theta_t$ and contact probabilities $c_t$:
\begin{equation}
\begin{aligned}
h_t &= \mathrm{GRU}\big(E(x_t),\,h_{t-1}\big), \\
(\Delta R_t,\ \tau_t,\ \Theta_t,\ c_t) &= D(h_t).
\end{aligned}
\label{eq:network}
\end{equation}

\paragraph{Root Anchoring.}
The root is a residual around the reference rather than integrated motion:
\begin{equation}
R^{\mathrm{root}}_t = R^{\mathrm{ref}}_t\,\Delta R_t, \quad p^{\mathrm{root}}_t = p^{\mathrm{ref}}_t + \tau_t.
\label{eq:poser}
\end{equation}
A zero output places the root at the tag's orientation and tracked position, so the network learns only the offset to the pelvis.
Because the anchors correct the track whenever ranges arrive, the root does not drift as an integrated velocity does.
A causal One Euro output filter~\cite{casiez2012oneeuro} smooths joint rotations and the root.

\paragraph{Objective.}
The poser minimizes physical penalties $\mathcal{P}$ and data terms $\mathcal{D}$ against the reference pose, with fixed weights $\lambda_i$: $\mathcal{L}_{\mathrm{pose}} = \sum_{i \in \mathcal{D}} \lambda_i\mathcal{L}_i + \sum_{i \in \mathcal{P}} \lambda_i\mathcal{L}_i$.
The data terms cover rotations, root position and velocity, heading, contacts and joint positions, and the penalties cover penetration, floating, skating and jerk.

\subsection{Rendering in the Room}
\label{sec:video}

We animate an avatar of Gaussians attached to an SMPL-X~\cite{pavlakos2019smplx} mesh~\cite{shao2024splattingavatar}, with the wearer's enrolled height and gender and none of their appearance, so no image of the person is captured or shown at run time; cameras are used only to collect and evaluate the dataset.
We render it~\cite{kerbl20233dgs} with a Gaussian scene reconstruction~\cite{liu2025vggtx,ye2025gsplat} registered to the room frame, so the estimated root places the person in the room directly.

\subsection{Training and Inference}
\label{sec:training}

We first train the denoiser on the real training sessions.
We pretrain the poser on AMASS~\cite{mahmood2019amass} motions with simulated tag readings, including orientation drift, range bias and blocked links, and then fine-tune it on the denoiser's output for the real training sessions.

%% file: sec/4_experiments.tex
\section{Experiments}
\label{sec:experiments}
\setcounter{topnumber}{1}  %

\begin{table*}[t]
  \centering
  \caption{Placement and physical plausibility. Root: unaligned root position error. RTE: the same after rigid alignment, per distance traveled. Phys-Err: body--floor contact error, the sum of Skating, Penetr. and Floating~\cite{yuan2023physdiff}. Without a room position (\xmark), Root and Phys-Err reflect the missing position. Bold/underlined: best/second best per dataset.}
  \label{tab:w2v}
  \footnotesize\setlength{\tabcolsep}{5.5pt}  %
\begin{tabular}{llcrrrrrr}
  \toprule
  Dataset & Model & Room pos. & Root (cm)$\downarrow$ & RTE (\%)$\downarrow$ & Skating (cm)$\downarrow$ & Penetr. (cm)$\downarrow$ & Floating (cm)$\downarrow$ & Phys-Err (cm)$\downarrow$ \\
  \midrule
   & Reference & \cmark & -- & -- & 0.1 & 0.0 & 1.3 & 1.5  \\
   & MobilePoser & \xmark & 529.3 & 8.3 & \textbf{0.6} & 99.5 & \textbf{0.0} & 100.1  \\
   & UMotion & \xmark & 543.5 & \textbf{3.8} & \underline{0.9} & 93.7 & \textbf{0.0} & 94.6  \\
   & UDP & \xmark & 593.6 & 9.3 & 1.3 & \underline{9.4} & \textbf{0.0} & \underline{10.7}  \\
   & UWB2Video & \cmark & \underline{11.4} & 6.0 & 16.8 & \textbf{0.2} & 43.8 & 60.8  \\
  \multirow{-6}{*}{\begin{tabular}[c]{@{}l@{}}IMUPoser-\\anchor\end{tabular}} & \textbf{AnchorPoser (ours)} & \cmark & \textbf{8.2} & \underline{3.9} & \underline{0.9} & \textbf{0.2} & \underline{1.6} & \textbf{2.7}  \\
  \midrule
   & Reference & \cmark & -- & -- & 0.1 & 0.0 & 2.3 & 2.4  \\
   & MobilePoser & \xmark & 664.8 & 2.1 & \textbf{0.6} & 107.3 & \textbf{0.0} & 107.9  \\
   & UMotion & \xmark & 549.5 & 0.9 & \textbf{0.6} & 90.8 & \textbf{0.0} & 91.4  \\
   & UDP & \xmark & 539.7 & 2.0 & 1.3 & 100.4 & \textbf{0.0} & 101.8  \\
   & UWB2Video & \cmark & \underline{13.6} & \underline{0.4} & 4.8 & \underline{0.4} & 2.7 & \underline{7.8}  \\
  \multirow{-6}{*}{\begin{tabular}[c]{@{}l@{}}UIP-\\anchor\end{tabular}} & \textbf{AnchorPoser (ours)} & \cmark & \textbf{9.7} & \textbf{0.3} & \underline{0.7} & \textbf{0.1} & \underline{2.4} & \textbf{3.2}  \\
  \midrule
   & Reference & \cmark & -- & -- & 0.2 & 0.0 & 1.0 & 1.2  \\
   & MobilePoser & \xmark & 589.8 & 6.0 & \textbf{0.7} & 101.6 & \textbf{0.0} & 102.3  \\
   & UMotion & \xmark & 543.3 & 4.8 & 1.0 & 91.6 & \textbf{0.0} & 92.5  \\
   & UDP & \xmark & 523.5 & 4.6 & 1.0 & \textbf{0.0} & 10.8 & 11.8  \\
   & UWB2Video & \cmark & \underline{8.2} & \underline{2.4} & 3.6 & \underline{0.1} & 1.5 & \underline{5.2}  \\
  \multirow{-6}{*}{\begin{tabular}[c]{@{}l@{}}GIP-\\anchor\end{tabular}} & \textbf{AnchorPoser (ours)} & \cmark & \textbf{6.9} & \textbf{2.1} & \underline{0.9} & \textbf{0.0} & \underline{1.1} & \textbf{2.0}  \\
  \midrule
   & Reference & \cmark & -- & -- & 0.3 & 0.2 & 0.4 & 0.9  \\
   & MobilePoser & \xmark & 504.3 & 4.0 & \textbf{0.5} & 96.2 & \textbf{0.0} & 96.7  \\
   & UMotion & \xmark & 517.4 & 7.8 & \underline{0.7} & 89.8 & \textbf{0.0} & 90.5  \\
   & UDP & \xmark & 536.2 & 14.8 & 1.0 & 99.1 & \textbf{0.0} & 100.0  \\
   & UWB2Video & \cmark & \underline{11.6} & \underline{1.9} & 4.1 & \underline{0.5} & 3.2 & \underline{7.7}  \\
  \multirow{-6}{*}{W2V} & \textbf{AnchorPoser (ours)} & \cmark & \textbf{7.6} & \textbf{1.4} & \underline{0.7} & \textbf{0.1} & \underline{1.8} & \textbf{2.6}  \\
  \bottomrule
  \end{tabular}
\end{table*}

\subsection{Experimental Setup}
\label{sec:setup}

\paragraph{Datasets.}
We collect W2V to evaluate wearable-to-video in a real room and will release it with our code (\cref{fig:w2v}).
Six body-worn tags record IMU and ranges to four fixed UWB anchors, with a static RGB-D camera and a scene scan, synchronized at 30\,Hz in one room frame.
Thirteen participants\footnote{All subjects gave informed consent under an IRB protocol approved by the University of North Carolina at Chapel Hill.} perform exercises and daily activities---such as arm raises, walking and sitting---in 264 sessions (1.6\,h).
We test on held-out second repetitions of six activities by the training subjects (30 sessions).
Depth-grounded GVHMR~\cite{shen2024gvhmr} gives the reference poses.
UIP-anchor, GIP-anchor and IMUPoser-anchor add simulated anchor ranges to public UIP-DB~\cite{armani2024uip}, GIP-DB~\cite{xue2025gip} and IMUPoser~\cite{mollyn2023imuposer}, scored against motion capture.

\paragraph{Baselines.}
We compare with UDP~\cite{hollidt2026udp}, fine-tuned from its released weights, and UMotion~\cite{liu2025umotion}, with its distance cleaning fit to our training split, both with their official code.
Both expect inter-sensor distances, which our tags do not measure, so we derive them by multilateration of the same anchor ranges our method receives.
MobilePoser~\cite{xu2024mobileposer}, fine-tuned by its official recipe, estimates pose and translation from consumer-device IMUs, and UWB2Video~\cite{toha2026uwb2video}, trained on each dataset with its official code, estimates them frame by frame from anchor ranges alone.

\paragraph{Metrics.}
Pose is scored with UDP's evaluator~\cite{armani2024uip,hollidt2026udp}.
Placement follows WHAM and GVHMR for RTE~\cite{shin2024wham,shen2024gvhmr}, and PhysDiff for penetration and floating~\cite{yuan2023physdiff}.
Renders are compared with the real camera by average keypoint distance (AKD)~\cite{tao2022dam} between ViTPose~\cite{xu2022vitpose} keypoints, temporal perceptual change (t-LPIPS)~\cite{chu2020tecogan} and Motion Fidelity~\cite{yatim2024spacetime}.

\subsection{Main Results}
\label{sec:results}

\paragraph{Full-Body Pose.}
AnchorPoser has the lowest SIP and MPJPE in most cases (\cref{tab:pose}).
On W2V, SIP and MPJPE are 8\% and 13\% lower than for the best baseline, MobilePoser.
Per session, our MPJPE is 6.1\,$\pm$\,1.1\,cm against MobilePoser's 7.0\,$\pm$\,1.7\,cm, and lower in most sessions.
On the benchmarks, which score pose against motion capture and lack the raw streams our denoiser reads, our poser alone improves on the strongest UWB baseline of each dataset by 9--25\% in SIP and 14--30\% in MPJPE.

\paragraph{Room Placement.}
AnchorPoser has the lowest root error on every dataset and the lowest RTE in most cases (\cref{tab:w2v}).
On W2V it is 7.6\,cm against 11.6\,cm for UWB2Video, lower in nearly every test session.
Every method is scored against the same reference, and our lead also holds against motion capture on the benchmarks.
The gain comes from root anchoring: with our root integrated instead, root error rises to 12.8\,cm (\cref{tab:ablation}).
Because the body is placed in the room, it also stands on the room's floor.
Our contact error is the lowest on every dataset, less than half of UWB2Video's, the only other method that places the body.

\paragraph{Video.}
In the real camera, our avatar's keypoints lie 11.3\,px from the person's, closer than every baseline's and even the reference render's 11.4\,px (\cref{tab:w2v-extra}).
Because every method shares the renderer, camera, scene and avatar, these differences come only from the estimated pose and position.
Its temporal LPIPS is also the closest to the reference's, and its motion fidelity the highest, 0.83 against at most 0.78.

\begin{table}[t]
  \centering
  \caption{Video on W2V against the real camera. AKD: mean ViTPose keypoint distance between render and real frame. t-LPIPS: closest to the reference is best. $^\ddagger$: no room position, shifted to the reference's first position. Bold/underlined: best/second best.}
  \label{tab:w2v-extra}
  \footnotesize
  \begin{tabular*}{\linewidth}{@{\extracolsep{\fill}}lrrr@{}}  %
  \toprule
  Method & AKD & t-LPIPS & Motion Fid.$\uparrow$ \\
   & (px)$\downarrow$ & ($\times10^{-3}$)$\approx$Ref. &  \\
  \midrule
  Reference & 11.4 & 4.35 & 0.93 \\
  MobilePoser$^\ddagger$ & 30.9 & \underline{5.00} & \underline{0.78} \\
  UMotion$^\ddagger$ & 85.7 & 3.68 & 0.53 \\
  UDP$^\ddagger$ & 111.3 & 5.25 & 0.67 \\
  UWB2Video & \underline{17.1} & 14.78 & 0.57 \\
  \textbf{AnchorPoser (ours)} & \textbf{11.3} & \textbf{4.15} & \textbf{0.83} \\
  \bottomrule
  \end{tabular*}
\end{table}

\begin{table}[t]
  \centering
  \caption{Simulated anchor layouts, with no model retrained. L1: UIP-anchor's own layout. L2--L5: new layouts in two rooms, with anchors in the corners (L2, L4) or at the walls (L3, L5). $^\ddagger$: no room position, so Phys-Err (as in \cref{tab:w2v}) mostly reflects a height offset. Bold/underlined: best/second best per layout.}
  \label{tab:rooms}
  \footnotesize\setlength{\tabcolsep}{5pt}
  \begin{tabular}{llrrrr}
  \toprule
  Layout & Model & MPJPE$\downarrow$ & SIP$\downarrow$ & Root$\downarrow$ & Phys-Err$\downarrow$ \\
   & & (cm) & ($^\circ$) & (cm) & (cm) \\
  \midrule
   & UMotion$^\ddagger$ & 13.6 & 31.1 & 549.5 & \underline{91.4} \\
   & UDP$^\ddagger$ & \underline{13.2} & \underline{28.8} & \underline{539.7} & 101.8 \\
  \multirow{-3}{*}{L1} & \textbf{Ours} & \textbf{9.5} & \textbf{20.0} & \textbf{9.7} & \textbf{3.2} \\
  \midrule
   & UMotion$^\ddagger$ & 13.6 & 31.1 & \underline{278.2} & \underline{91.4} \\
   & UDP$^\ddagger$ & \underline{10.9} & \underline{23.4} & 307.6 & 100.3 \\
  \multirow{-3}{*}{L2} & \textbf{Ours} & \textbf{10.3} & \textbf{22.3} & \textbf{12.8} & \textbf{2.4} \\
  \midrule
   & UMotion$^\ddagger$ & 13.5 & 31.0 & \underline{278.2} & \underline{91.3} \\
   & UDP$^\ddagger$ & \underline{10.9} & \underline{23.8} & 328.0 & 100.4 \\
  \multirow{-3}{*}{L3} & \textbf{Ours} & \textbf{10.8} & \textbf{23.5} & \textbf{15.4} & \textbf{6.3} \\
  \midrule
   & UMotion$^\ddagger$ & 13.6 & 31.1 & \underline{263.9} & \underline{91.4} \\
   & UDP$^\ddagger$ & \underline{10.7} & \underline{23.1} & 301.9 & 100.2 \\
  \multirow{-3}{*}{L4} & \textbf{Ours} & \textbf{10.3} & \textbf{22.4} & \textbf{13.2} & \textbf{3.8} \\
  \midrule
   & UMotion$^\ddagger$ & 13.5 & 31.0 & \underline{263.9} & \underline{91.3} \\
   & UDP$^\ddagger$ & \textbf{10.8} & \textbf{23.6} & 319.3 & 100.4 \\
  \multirow{-3}{*}{L5} & \textbf{Ours} & \underline{10.9} & \underline{23.7} & \textbf{17.2} & \textbf{8.8} \\
  \bottomrule
  \end{tabular}
\end{table}

\begin{table}[t]
  \centering
  \caption{Unseen subjects on W2V: all models retrained without two subjects and tested on their 36 sessions. $^\ddagger$ and marks as in \cref{tab:rooms}.}
  \label{tab:unseen}
  \footnotesize\setlength{\tabcolsep}{5pt}
  \begin{tabular}{lrrrr}
  \toprule
  Model & MPJPE$\downarrow$ & SIP$\downarrow$ & Root$\downarrow$ & Phys-Err$\downarrow$ \\
   & (cm) & ($^\circ$) & (cm) & (cm) \\
  \midrule
  UMotion$^\ddagger$ & \underline{10.8} & \underline{23.8} & 497.5 & \underline{88.9} \\
  UDP$^\ddagger$ & 12.5 & 25.4 & \underline{430.3} & 98.4 \\
  \textbf{Ours} & \textbf{6.9} & \textbf{15.0} & \textbf{12.1} & \textbf{2.3} \\
  \bottomrule
  \end{tabular}

  \vspace{4pt}
  \caption{Faulty ranges on W2V. Faulty: the 22 test sessions with invalid ranges (beyond 15\,m). Fault-free: the other eight. $^\ddagger$ and marks as in \cref{tab:rooms}.}
  \label{tab:faulty}
  \footnotesize\setlength{\tabcolsep}{5pt}
  \begin{tabular}{llrrrr}
  \toprule
  Sessions & Model & MPJPE$\downarrow$ & SIP$\downarrow$ & Root$\downarrow$ & Phys-Err$\downarrow$ \\
   & & (cm) & ($^\circ$) & (cm) & (cm) \\
  \midrule
   & UMotion$^\ddagger$ & 8.9 & 21.9 & \underline{499.4} & \underline{86.6} \\
   & UDP$^\ddagger$ & \underline{8.2} & \underline{17.6} & 534.2 & \underline{86.6} \\
  \multirow{-3}{*}{Fault-free} & \textbf{Ours} & \textbf{5.1} & \textbf{10.9} & \textbf{6.0} & \textbf{2.2} \\
  \midrule
   & UMotion$^\ddagger$ & \underline{10.2} & \underline{19.3} & \underline{526.5} & \underline{92.5} \\
   & UDP$^\ddagger$ & 13.1 & 25.6 & 537.3 & 106.9 \\
  \multirow{-3}{*}{Faulty} & \textbf{Ours} & \textbf{6.4} & \textbf{12.6} & \textbf{8.4} & \textbf{2.8} \\
  \bottomrule
  \end{tabular}

  \vspace{4pt}
  
  \caption{Ablations on W2V, each retrained. w/o denoiser: calibrated readings. w/o physics grounding: measurements learned directly. w/o root track: root integrated. Bold: full model.}
  \label{tab:ablation}
  \footnotesize\setlength{\tabcolsep}{3pt}
  \begin{tabular}{lrrrrr}
  \toprule
  Ablation & MPJPE$\downarrow$ & SIP$\downarrow$ & Jitter$\downarrow$ & Root$\downarrow$ & Phys-Err$\downarrow$ \\
   & (cm) & ($^\circ$) & (km/s$^3$) & (cm) & (cm) \\
  \midrule
  w/o IMU & 8.2 & 16.1 & 0.05 & 8.5 & 2.4 \\
  w/o UWB & 6.5 & 12.9 & 0.05 & 16.8 & 5.1 \\
  w/o denoiser & 6.3 & 12.6 & 0.03 & 9.3 & 2.6 \\
  w/o physics grounding & 7.1 & 14.2 & 0.09 & 9.6 & 2.3 \\
  w/o root track & 6.6 & 13.1 & 0.06 & 12.8 & 5.3 \\
  \textbf{Ours (full)} & \textbf{6.1} & \textbf{12.2} & \textbf{0.04} & \textbf{7.6} & \textbf{2.6} \\
  \bottomrule
  \end{tabular}
\end{table}

\paragraph{Inference Speed.}
Our full pipeline keeps up with a replayed 30\,Hz stream.
We replay the raw sensor files at their recorded rate on one RTX 6000 Ada.
Our pipeline, including the denoiser and rendering at 640$\times$480, takes 27.5\,ms per W2V tick, within the 33.3\,ms budget, and on the benchmarks it has the lowest delay of all methods (\cref{tab:pose}).
UDP waits for each 2.83\,s chunk, and UMotion falls behind the stream.

\subsection{Generalization and Robustness}
\label{sec:rooms}

\paragraph{Unseen Anchor Layouts.}
We test whether AnchorPoser places the body in new anchor layouts without retraining.
We simulate UIP-anchor in four new anchor layouts of two tape-measured rooms and compare our model with UMotion and UDP, which share our sensing (\cref{tab:rooms}).
In every new layout, AnchorPoser's mean root error is at most 17.2\,cm, against over 2.6\,m for both baselines, and it has the lowest pose error in nearly every layout.
As a result, a new layout needs only its anchor positions.

\paragraph{Unseen Subjects.}
We test whether AnchorPoser generalizes to people it never trained on.
We retrain every learned component of the three models without two subjects and test on their 36 sessions (\cref{tab:unseen}).
AnchorPoser has the lowest pose error, 6.9\,cm MPJPE against 10.8\,cm for UMotion, and its mean root error is 12.1\,cm, against over 4\,m for both UWB+IMU baselines.
As a result, its lead does not depend on knowing the wearer.

\paragraph{Faulty Ranges.}
We test whether AnchorPoser stays accurate when a tag reports faulty ranges.
In our dataset, some tags report invalid distances or motion measurements.
We compare such faulty sessions with fault-free ones (\cref{tab:faulty}).
On the faulty sessions, AnchorPoser's MPJPE rises only from 5.1 to 6.4\,cm and its root error from 6.0 to 8.4\,cm, while UDP's MPJPE rises from 8.2 to 13.1\,cm.
AnchorPoser leads both UWB+IMU baselines on every metric in both groups.
As a result, a tag with faulty ranges barely affects it.

\begin{figure*}[t]
  \centering
  \includegraphics[width=\linewidth]{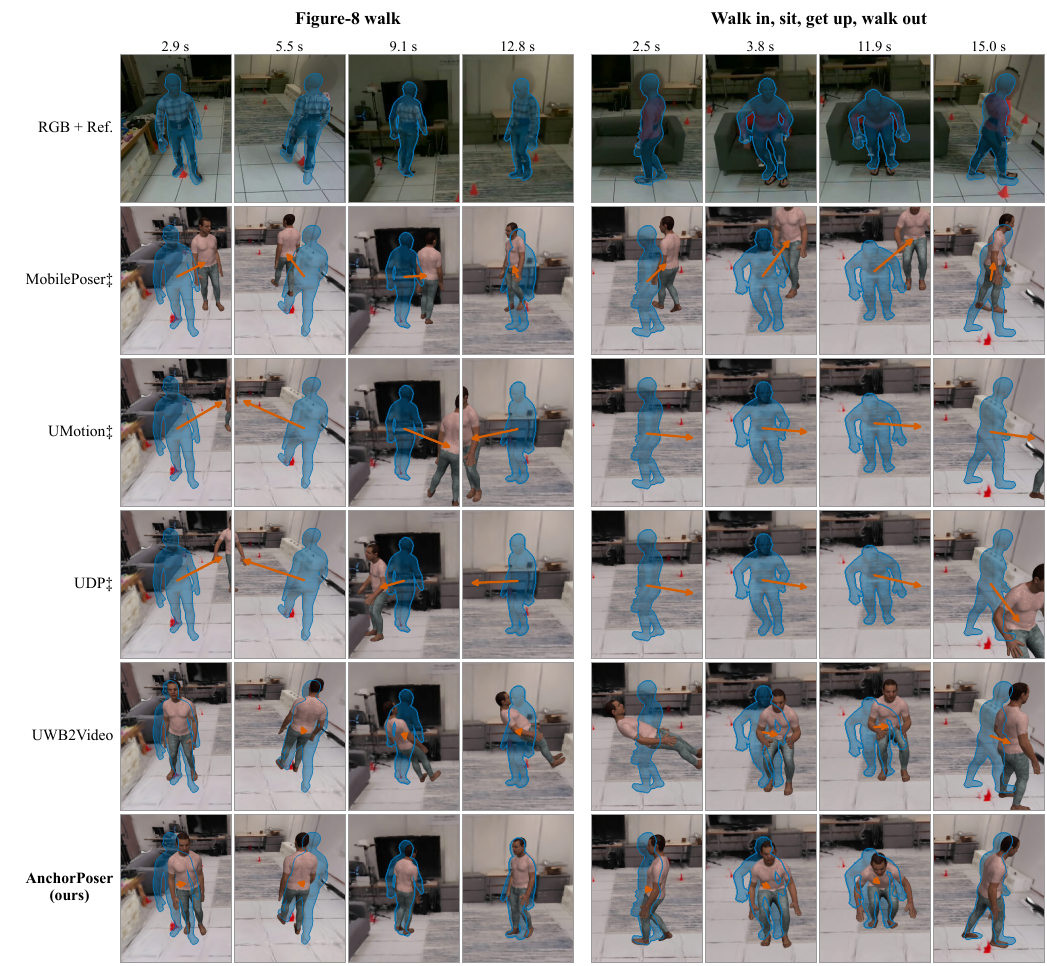}
  \caption{Qualitative results: a figure-8 walk (left) and a walk in, sit, get up and walk out (right). Top row: the camera frame with the reference in blue. Other rows: each method's render, with the reference outlined in blue; where an avatar fills the outline, it matches the person. Columns share one tick and crop. UWB2Video and ours place the body in the room; $\ddagger$: no room position, shifted to the reference's start and onto the floor for display. Arrows point from the reference's root to each method's root (to the crop edge if outside).}
  \label{fig:qualitative}
\end{figure*}

\subsection{Ablation Studies}
\label{sec:ablation}

\paragraph{Sensors.}
We test each sensor by retraining without it (\cref{tab:ablation}).
Without the IMUs, MPJPE rises to 8.2\,cm and root error to 8.5\,cm.
Without UWB, root error more than doubles to 16.8\,cm, worse in nearly every session, and MPJPE to 6.5\,cm.
As a result, the IMUs carry the pose and UWB the placement, and only together do they give both.

\paragraph{Denoiser.}
We test the denoiser by using calibrated readings in its place.
The denoiser narrows the line-of-sight range spread from 0.18 to 0.10\,m, and its two-sigma intervals cover 86--96\% of its errors.
Without it, root error rises by 22\% (7.6 to 9.3\,cm), and pose error with it, in most sessions.
As a result, cleaner readings place the person better.

\paragraph{Physics Grounding.}
We test the sensor physics by learning orientation, displacement and range directly from the raw streams.
Heading is then lost (100.4$^\circ$ against 10.9$^\circ$ error), MPJPE and SIP rise by 16\% and root error by 26\%.
As a result, the sensor physics keeps the heading.

\paragraph{Root Track.}
We test root anchoring by letting the poser integrate its predicted root displacement from the true first position instead.
Root error then rises from 7.6 to 12.8\,cm and MPJPE by 8\%, worse in most sessions.
As a result, anchoring the root, not integrating it, places the person.

\subsection{Qualitative Results}
\label{sec:qualitative}

We test whether each method keeps the avatar on the person in the room.
\cref{fig:qualitative} compares the methods on a figure-8 walk and a sitting session.
MobilePoser, UMotion and UDP have no room position, so even when started at the reference they fall away from the person, often out of the crop.
UWB2Video stays near the person but tilts, turns or misplaces the body.
AnchorPoser stays on the reference's body in every column as the person walks, turns, sits and gets up.
As a result, only AnchorPoser's video shows the person where they are.
More results are in the supplement.

\section{Conclusion}
\label{sec:conclusion}

We have shown that body-worn tags ranging to fixed UWB anchors can produce avatar video of a person in their own room, with no camera at run time.
Two choices make this work.
The denoiser keeps the sensor physics and learns corrections only where a worn tag breaks its assumptions, and the poser anchors the root to a measured track instead of integrating motion.
On W2V, AnchorPoser places the body 7.6\,cm from the reference against 11.6\,cm for the next best method; it has the lowest placement error on every dataset and the lowest pose error in most cases, and runs in real time.
Our approach is a generic sensor-to-video framework; in future work, we plan to turn other non-visual modalities, such as mmWave and WiFi, into realistic activity videos.

%% file: sec/5_suppl.tex
\clearpage
\setcounter{page}{1}
\maketitlesupplementary
\setcounter{section}{0}\renewcommand{\thesection}{S.\arabic{section}}%
\setcounter{table}{0}\renewcommand{\thetable}{S\arabic{table}}
\setcounter{figure}{0}\renewcommand{\thefigure}{S\arabic{figure}}
\renewcommand{\dbltopfraction}{0.9}%
\setcounter{topnumber}{99}%

\section{Method}
\label{sec:supp-derivation}%

This section extends \cref{sec:method}, and each subsection extends the main-paper subsection of the same title.

\subsection{Physics-Grounded Denoiser}
\label{sec:supp-denoiser}

This section derives each line of \cref{eq:denoiser} and shows how a worn tag breaks the assumption that its learned term fixes.

\paragraph{Orientation.}
The fused orientation $\hat{R}_t$ maps a vector from the sensor frame to the room frame, and the mounting $S_t$ maps it from the segment frame to the sensor frame, so their product $\hat{R}_t S_t$ is the segment orientation while the sensor stays rigidly attached.
A worn tag shifts and rotates on the body, so $S_t$ tracks the current attachment, and the correction $\delta_t \in \mathbb{R}^3$ rotates the result in the room frame about the axis of $\delta_t$ by the angle $\|\delta_t\|$.
The exponential map~\cite{forster2017preintegration} turns $\delta_t$ into a valid rotation for every $\delta_t$, and a zero correction keeps the fused orientation.

\paragraph{Displacement.}
A tilt error of angle $\varphi$ leaks $\|g\|\sin\varphi$ of gravity $g$ into the horizontal plane, and double integration turns this bias into a position error that grows quadratically with time.
With the $z$ axis pointing up and $g = (0, 0, 9.81)$\,m/s$^2$, the acceleration in the room frame is $\ddot{p}_u = \exp([\delta_u]_\times)\hat{R}_u a_u - g$, because the specific force $a_u$ includes gravity.
The displacement thus reuses the orientation correction $\delta_u$ and needs no learned term of its own.
The mounting does not appear, because the accelerometer measures in the sensor frame.
With $p_t$ and $v_t$ the position and velocity of the sensor, double integration over the window from $t - T$ to $t$ gives:
\begin{equation*}
p_t = p_{t-T} + v_{t-T}\,T + \int_{t-T}^{t}\!\int_{t-T}^{s} \ddot{p}_u\,du\,ds .
\end{equation*}
The initial velocity $v_{t-T}$ is not measured, so we define the displacement as the part that the window's measurements determine, $\Delta p_t = p_t - p_{t-T} - v_{t-T}\,T$, which is the double integral in \cref{eq:denoiser}, as in IMU preintegration~\cite{forster2017preintegration}.
The tag tracker estimates the velocity as part of its state.

\paragraph{Range.}
A UWB range $\rho_{t,j}$ to anchor $j$ at position $\ell_j$ is the distance plus constant tag and anchor offsets and a residual error:
\begin{equation*}
\rho_{t,j} = \|p_t - \ell_j\| + b^{\mathrm{tag}} + b^{\mathrm{anc}}_j + \epsilon_{t,j} .
\end{equation*}
Calibration estimates the offsets once and removes them, $r_{t,j} = \rho_{t,j} - b^{\mathrm{tag}} - b^{\mathrm{anc}}_j$.
When the body blocks the line of sight, the signal arrives late and the range is biased upward, so the residual error depends on blockage.
The network predicts its mean, the range correction $\mu_{t,j}$, from the tag's range and IMU history.

\paragraph{Supervision.}
The targets come from the reference pose: its segment orientation for $R_t$, one mounting per session and tag for $S_t$, its displacement over the window for $\Delta p_t$, and the distance $\|p^{*}_t - \ell_j\|$ from the tag's reference position $p^{*}_t$ for $\tilde{r}_{t,j}$.
The negative log-likelihood of \cref{sec:denoiser} sums over the dimensions of each measurement.
Integration fixes the displacement's value, so its loss trains only the variance.

\subsection{Room-Anchored Poser}
\label{sec:supp-poser}

This section derives the tracker's motion noise in \cref{eq:tracker}, details how the root tag's reference is formed, and explains why the root residual stays small.

\paragraph{Tag Tracking.}
Each tag's state holds its position $p$, velocity $v$ and a room-frame accelerometer bias $b_a$.
The state propagates with the room-frame acceleration $\ddot{p}_t$ of the displacement model, and each range corrects it.
The motion noise follows a white-noise acceleration model with density $q_t$ per axis~\cite{barshalom2001estimation}.
Over the denoiser's window $T$, starting from a known velocity, this model gives a position variance of $q_t T^3/3$.
Setting it equal to the predicted displacement variance $\sigma^2_{\Delta p,t}$ gives $q_t = 3\sigma^2_{\Delta p,t}/T^3$ (\cref{eq:tracker}), so the motion noise follows the denoiser's uncertainty at every tick.
When a tag's IMU samples are missing, the state propagates with constant velocity, and range updates continue.

\paragraph{Root Reference.}
Ranges fix a tag's position but not its orientation.
The reference orientation $R^{\mathrm{ref}}_t$ therefore has the root tag's IMU as its only source, so it holds its last value while those samples are missing.
The reference position $p^{\mathrm{ref}}_t$ has the ranges as a second source and keeps following them through such gaps.

\paragraph{Root Anchoring.}
The residual in \cref{eq:poser} stays small because the root tag is worn on the root segment.
Solving \cref{eq:poser} gives $\Delta R_t = (R^{\mathrm{ref}}_t)^\top R^{\mathrm{root}}_t$, the pelvis orientation relative to the tag, and $\tau_t = p^{\mathrm{root}}_t - p^{\mathrm{ref}}_t$, the room-frame offset from the tag to the pelvis.
Their magnitudes depend only on how the tag sits on the body, so the network learns a body-sized correction that does not depend on where the person is in the room.

\subsection{Rendering in the Room}
\label{sec:supp-video}

This section explains why we render with 3D Gaussians and how the scene and the avatar of \cref{sec:video} are built and rendered.

\paragraph{Design Rationale.}
We render with explicit 3D Gaussians rather than a pose-conditioned video generator, so the estimated pose and position alone determine every frame.
Unlike diffusion models that animate a reference image~\cite{hu2024animateanyone,niu2026anicrafter}, the renderer has no learned model, so it cannot invent motion.
It runs per tick, causally, within the 30\,Hz budget.

\paragraph{Scene.}
We reconstruct the room once, offline, from DSLR and phone images.
Structure from motion~\cite{schoenberger2016sfm} provides the initial camera poses and points, and 3D Gaussian Splatting~\cite{kerbl20233dgs,ye2025gsplat} reconstructs the room while refining those poses.
Tape measurements register the reconstruction to the metric room frame, and a fit to the room's planes refines the registration.
\Cref{fig:supp-scene} shows the room from above with the four anchors and the camera.

\paragraph{Avatar.}
The body shape $\beta$ is transferred~\cite{pavlakos2019smplx} from the SMPL body that the poser uses for the wearer, and the colors come from a generic albedo for the wearer's gender.
At each tick, the estimated root orientation and joint rotations pose the mesh, and its root joint is placed at the estimated root position.
Each Gaussian keeps fixed barycentric coordinates on its mesh triangle and takes its orientation from the triangle's tangent frame, so it moves and rotates with the mesh.

\paragraph{Shading and Rasterization.}
Each avatar Gaussian is shaded at every tick from its current normal, because the generic albedo carries no lighting.
The avatar and the scene are then rasterized together~\cite{kerbl20233dgs}, so the room and the body occlude each other with consistent depth.

\paragraph{Viewpoint.}
We evaluate from each session's own camera, so the renders can be compared with the footage it recorded, and \cref{sec:supp-qualitative} shows other viewpoints.

\subsection{Training and Inference}
\label{sec:supp-impl}

This section gives the settings behind \cref{sec:training} and the run-time details of each module.

\paragraph{Denoiser Training.}
The networks are causal dilated convolutions over the IMU and range histories, with receptive fields of 2.1\,s and 1.0\,s, respectively.
A GRU carries the mounting $S_t$, and small heads give the other outputs.
An embedding of the tag index $k$ tells the shared network which tag it reads.
The last layer starts near zero, so training starts from the calibrated orientation and learns only its error.
The mounting target is the rotation that best maps the fused orientation to the reference segment orientation over a session, in the least-squares sense.
Both integrals of the displacement use the trapezoid rule on the 30\,Hz grid over $T = 15$ ticks (0.5\,s), and the target applies the same integration to the reference tag positions, with the initial velocity from a central difference.
We train for 6,000 steps with batch size 32, AdamW, learning rate $10^{-3}$, weight decay $10^{-4}$ and a cosine schedule, augmenting mounting variation with random sensor-frame rotations.
The denoiser has 0.2M parameters and trains in about 9 minutes on one NVIDIA L40S.

\paragraph{Pretraining Simulation.}
Virtual sensors follow an error model fit on the training sessions.
Pretraining uses only the four anchors of our room: each AMASS clip is placed in the room, and the whole window turns by a random yaw about the anchors' centroid.
The new layouts of \cref{sec:rooms} are therefore never seen in training.
Each IMU has white accelerometer and gyroscope noise, a constant gyroscope bias of up to $\pm$3$^\circ$/s per window, a magnetometer disturbance and short dropouts.
Its orientation comes from a filter tuned to the tags' on-board fusion, so tilt error leaks gravity into the displacement as on real sensors.
Each range has a constant per-link bias ($\sigma$ 0.11--0.19\,m), correlated jitter ($\sigma$ 0.11--0.17\,m), dropouts and, on links the body blocks, a positive excess of 0.11--0.30\,m on average.
No denoiser runs on these simulated measurements, so the poser's variance inputs are the simulator's per-tag noise levels.

\paragraph{Poser Training.}
The poser's encoder and decoder are small multilayer perceptrons, and its state is a two-layer GRU of 512 units, with 3.6M parameters in total.
The loss weights $\lambda_i$ are 1 for rotations, 5 for root position, 5 for root velocity, 0.5 for heading, 0.5 for contacts, 1 for forward-kinematics joint positions, 0.5 for penetration, 0.1 for floating, 0.05 for skating and 0.002 for jerk.
Both training stages run 20,000 AdamW steps with batch size 16 on 200-tick windows, learning rate $2\times10^{-4}$ and weight decay 0.01, and each tag's IMU or UWB is dropped for a whole window with probability 0.1.
Pretraining takes about 1.7 hours and fine-tuning about 39 minutes, both on one NVIDIA L40S, and fine-tuning selects its checkpoint by room-frame joint error on validation.

\paragraph{Inference.}
The tag tracker propagates with the same trapezoid rule as the displacement.
Without IMU samples, its motion noise density is 0.5\,m$^2$/s$^3$.
Each track starts at the first least-squares fix with well-conditioned anchor geometry, fused with a Gaussian prior whose variance matches a uniform distribution over the room.
When the fix's height reaches the floor or the ceiling, the prior supplies the height.
The One Euro filter runs without speed adaptation, on the 6D joint rotations and the root position, channel by channel.

\paragraph{Rendering.}
The scene reconstruction compensates for the phone's per-frame image processing~\cite{deutsch2026ppisp}.
The generic albedo is Meshcapade's SMPL-X sample for each gender (CC BY-NC 4.0), and the hands, jaw and eyes stay at rest.
Shading combines Lambertian diffuse, ambient and small Blinn-Phong specular terms with baked ambient occlusion, under one light above the room on the camera side.

\section{Experiments}
\label{sec:supp-experiments}

This section extends \cref{sec:experiments}, and each subsection extends the main-paper subsection of the same title.

\subsection{Experimental Setup}
\label{sec:supp-setup}

This section details the datasets, baselines and metrics of \cref{sec:setup}.

\subsubsection{Datasets}

\begin{figure}[t]%
  \centering
  \begin{subfigure}{\linewidth}\centering
    \includegraphics{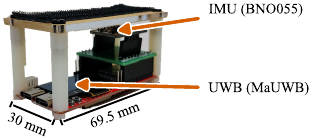}%
    \caption{Sensor node}\label{fig:supp-node}
  \end{subfigure}\\[4pt]
  \begin{subfigure}{\linewidth}\centering
    \includegraphics[width=\linewidth]{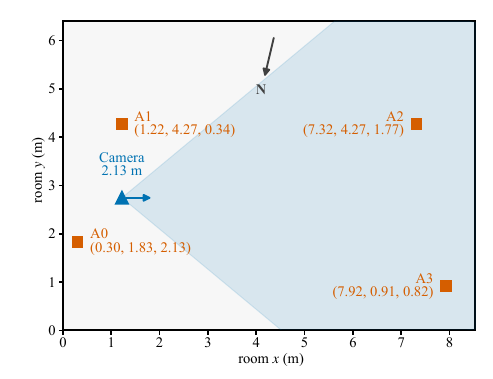}
    \caption{Room from above}\label{fig:supp-scene}
  \end{subfigure}
  \caption{W2V capture setup in detail, extending \cref{fig:w2v}. (a)~One of the six tags, with its IMU, its UWB and the size of the UWB board. (b)~The room from above in the room frame (origin at a floor corner, $z$ up), with each anchor's $(x, y, z)$ in meters and the camera of \cref{fig:qualitative} with its field of view. N: magnetic north.}
  \label{fig:supp-setup}
\end{figure}

\paragraph{W2V Dataset.}
The 13 subjects, ten male and three female, are 157--190\,cm tall, and the camera records from one of two viewpoints (\cref{fig:supp-setup}).
Their activities also include marching, boxing, squats, lying, drinking and lifting objects.
Besides the 30 test sessions, 23 sessions from other subjects form the validation split, leaving 211 for training.
A tape-measured floor plan defines the room frame, in which we place the anchors, calibrate the camera and register the scene.
From training sessions only, we fit one IMU heading per scene by matching tag acceleration to camera-tracked body points, the UWB tag and anchor biases from a T-pose, and each subject's T-pose mounting.
For the reference pose, GVHMR~\cite{shen2024gvhmr} estimates the SMPL pose from the RGB video with our calibrated intrinsics, and we transfer it to each subject's gendered SMPL fitted to the tape-measured height, scale it per frame to the RealSense depth and place it in the room.
Over the 30 test sessions (1,884 frames), the grounded body lies a median 6.6\,cm from the measured depth on body pixels, with a bias of $+0.8$\,cm.

\begin{table*}[t]%
  \centering
  \caption{Zero-shot results: no model is fine-tuned on the dataset. Baselines run from their released weights, and our poser from its AMASS pretraining, simulated with each dataset's noise levels. $^\S$: released weights fine-tuned on this dataset, not ranked. AKD and Motion Fid.: W2V only. Room pos.: whether the body is placed in the room. Bold/underlined: best/second best per dataset.}
  \label{tab:zs}
  \footnotesize\setlength{\tabcolsep}{3.6pt}  %
\begin{tabular}{llcrrrrrrr}
  \toprule
  Dataset & Model & Room pos. & MPJPE (cm)$\downarrow$ & SIP ($^\circ$)$\downarrow$ & Jitter (km/s$^3$)$\downarrow$ & Root (cm)$\downarrow$ & Phys-Err (cm)$\downarrow$ & AKD (px)$\downarrow$ & Motion Fid.$\uparrow$ \\
  \midrule  %
   & MobilePoser$^\S$ & \xmark & 6.1 & 13.4 & 0.10 & 508.4 & 100.2 & -- & -- \\
   & UMotion & \xmark & \underline{27.2} & \underline{51.7} & 0.78 & \underline{543.5} & 88.2 & -- & -- \\
   & UDP & \xmark & 30.3 & 60.1 & \underline{0.52} & 613.8 & \underline{15.7} & -- & -- \\
  \multirow{-4}{*}{\begin{tabular}[c]{@{}l@{}}IMUPoser-\\anchor\end{tabular}} & \textbf{AnchorPoser (ours)} & \cmark & \textbf{8.0} & \textbf{17.8} & \textbf{0.05} & \textbf{13.4} & \textbf{4.3} & -- & -- \\
  \midrule
   & MobilePoser & \xmark & \underline{13.7} & \underline{29.6} & \underline{0.05} & 796.7 & 101.6 & -- & -- \\
   & UMotion & \xmark & 17.7 & 41.8 & 0.62 & \underline{549.5} & 86.5 & -- & -- \\
   & UDP & \xmark & 20.5 & 45.0 & 0.41 & 1262.1 & \underline{17.3} & -- & -- \\
  \multirow{-4}{*}{\begin{tabular}[c]{@{}l@{}}UIP-\\anchor\end{tabular}} & \textbf{AnchorPoser (ours)} & \cmark & \textbf{13.5} & \textbf{27.5} & \textbf{0.03} & \textbf{18.2} & \textbf{3.4} & -- & -- \\
  \midrule
   & MobilePoser & \xmark & \underline{12.3} & \underline{27.3} & \underline{0.21} & 639.3 & 109.2 & -- & -- \\
   & UMotion & \xmark & 14.4 & 38.3 & 0.30 & \underline{543.3} & 90.6 & -- & -- \\
   & UDP & \xmark & 16.2 & 40.3 & 0.23 & 602.3 & \underline{14.1} & -- & -- \\
  \multirow{-4}{*}{\begin{tabular}[c]{@{}l@{}}GIP-\\anchor\end{tabular}} & \textbf{AnchorPoser (ours)} & \cmark & \textbf{9.3} & \textbf{24.6} & \textbf{0.04} & \textbf{14.5} & \textbf{3.1} & -- & -- \\
  \midrule
   & MobilePoser & \xmark & \textbf{8.4} & \underline{18.0} & 0.14 & \underline{502.1} & 95.8 & \underline{42.4} & \textbf{0.77} \\
   & UMotion & \xmark & 32.3 & 92.1 & 0.36 & 517.4 & 66.8 & 108.2 & 0.09 \\
   & UDP & \xmark & 23.3 & 56.7 & \underline{0.13} & 506.2 & \underline{12.8} & 127.5 & 0.50 \\
  \multirow{-4}{*}{W2V} & \textbf{AnchorPoser (ours)} & \cmark & \underline{8.6} & \textbf{17.4} & \textbf{0.04} & \textbf{16.7} & \textbf{4.2} & \textbf{20.4} & \underline{0.74} \\
  \bottomrule
\end{tabular}
\end{table*}
\begin{table*}[t]
  \centering
  \caption{VBench scores ($\uparrow$) on W2V. All methods share one renderer, so the best score is the closest to the reference render (the camera reference rendered the same way). [$n$]: videos, out of 30, that VBench scores for temporal flickering. Gap: mean absolute difference from the reference render. $^\ddagger$ as in \cref{tab:w2v-extra}. Bold/underlined: closest/second closest.}
  \label{tab:vbench}
  \footnotesize
  \begin{tabular*}{\linewidth}{@{\extracolsep{\fill}}lrrrrrrr@{}}
  \toprule
  Method & Subject cons.$\uparrow$ & Background cons.$\uparrow$ & Temp. flicker$\uparrow$ & Motion smooth.$\uparrow$ & Aesthetic$\uparrow$ & Imaging$\uparrow$ & Gap$\downarrow$ \\
  \midrule
  Reference render & 97.57 & 96.85 & 99.87 [27] & 99.77 & 56.52 & 63.45 & -- \\
  MobilePoser$^\ddagger$ & 97.75 & \underline{96.76} & \textbf{99.86} [30] & \textbf{99.76} & 55.49 & \textbf{63.38} & \underline{0.23} \\
  UMotion$^\ddagger$ & \underline{97.71} & 97.29 & 99.91 [30] & \textbf{99.78} & 54.62 & 62.89 & 0.52 \\
  UDP$^\ddagger$ & 96.18 & 96.03 & 99.84 [28] & \underline{99.75} & \underline{56.01} & \underline{63.17} & 0.51 \\
  UWB2Video & 97.35 & \textbf{96.84} & 99.80 [11] & 99.59 & 57.11 & 63.01 & 0.25 \\
  \textbf{AnchorPoser (ours)} & \textbf{97.47} & 96.95 & \underline{99.85} [29] & \textbf{99.76} & \textbf{56.47} & 63.14 & \textbf{0.10} \\
  \bottomrule
  \end{tabular*}
\end{table*}
\begin{figure*}[t]%
  \centering
  \includegraphics[width=\linewidth]{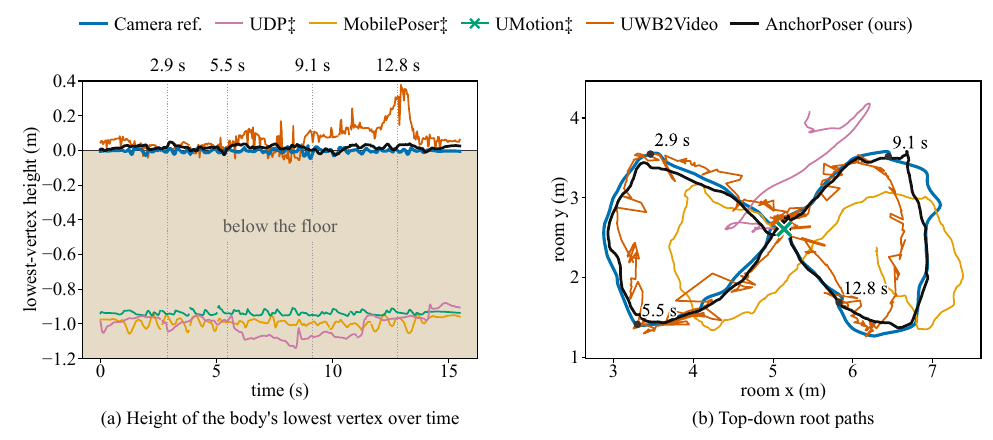}%
  \begin{subfigure}{0pt}\phantomcaption\label{fig:floor-ts}\end{subfigure}%
  \begin{subfigure}{0pt}\phantomcaption\label{fig:traj-walk}\end{subfigure}%
  \caption{Floor contact and root paths in a \mbox{figure-8} walk. (a)~Height of the body's lowest vertex: below 0, the body sinks into the floor; above, it floats. (b)~Root paths from above, with the reference from the camera. Dotted lines in (a) and dots in (b) mark the same instants. $^\ddagger$:~no room position, so in (a) the body sits about 1\,m below the floor and in (b) the path starts at the reference's start. UMotion estimates no translation, so its root is a single point. AnchorPoser stays on the floor and on the person's path.}
  \label{fig:floor-walk}
\end{figure*}

\paragraph{UIP-anchor.}
UIP-DB~\cite{armani2024uip} provides IMU signals, real inter-tag UWB distances and motion-capture reference poses, but no raw gyroscope or magnetometer readings.
We keep its IMU and reference motion and replace the UWB with ranges from UDP's sensor vertices to four fixed, non-coplanar anchors placed as in our room, simulated with noise fit on its real UWB, and our method runs without the denoiser.
Its test split has 15 sequences.

\paragraph{GIP-anchor.}
GIP-DB~\cite{xue2025gip}, as processed by UDP~\cite{hollidt2026udp}, provides IMU signals, real inter-tag UWB distances and reference poses.
We build it like UIP-anchor, with noise fit on its real UWB.
All five methods use its 718/96/98 split, whose test body shapes are unseen in training.

\paragraph{IMUPoser-anchor.}
The IMUPoser dataset~\cite{mollyn2023imuposer} provides five consumer-device IMU streams and reference poses, but no UWB.
We map its pocket IMUs to our knee tags, simulate the root-tag IMU and the anchor ranges with our pretraining models for every method, and run our method without the denoiser.
As in prior work~\cite{xu2024mobileposer}, participants 9 and 10 form its test split of 34 sequences.

\subsubsection{Baselines}

\paragraph{UDP.}
UDP is fine-tuned for five epochs on the same 211 training sessions, with its own checkpoint selection and translation.
Its UWB guidance weight is 50, the value its paper uses for real UWB~\cite{hollidt2026udp}.
It reads future ticks, so it is not causal.

\paragraph{UMotion.}
UMotion keeps its released network weights.
It uses a constant 8\,cm UWB standard deviation, as in UDP's rerun of it.
It starts from the rest pose with the root tag's orientation and uses its own neutral body, shaped by the tape-measured height.

\paragraph{MobilePoser.}
MobilePoser reads all five of its inputs: both wrists, the head and, as its pocket inputs, the knee tags.
It runs in its online mode, which reads five future ticks, so it is not causal.
It is fine-tuned for 15 epochs.

\paragraph{UWB2Video.}
UWB2Video is trained from scratch and receives the same ranges, including the faulty ones.
It predicts SMPL instead of SMPL-X and fits one correction prior per training split instead of per subject.
It has 1.2M parameters, against 3.8M for ours.

\subsubsection{Metrics}

\paragraph{Pose Metrics.}
UDP's evaluator aligns MPJPE at the root and sets root, ankle, foot, wrist and hand rotations to identity.
On W2V, it uses each subject's gendered SMPL and averages sessions equally.
Ablations use the protocols of \cref{tab:pose,tab:w2v}.

\paragraph{Placement Metrics.}
Placement is scored in each dataset's anchor frame: Root is the unaligned root position error, and RTE is the root error after rigid alignment per distance traveled, as in WHAM~\cite{shin2024wham} with GVHMR's definition~\cite{shen2024gvhmr}.
Skating is foot motion per tick during reference contact, and penetration and floating are the distances of the lowest body vertex below and above the floor, with a 0.5\,cm tolerance, following PhysDiff~\cite{yuan2023physdiff}.
On W2V, RTE averages sessions equally; Root, skating, penetration and floating average all scored ticks.

\paragraph{Video Metrics.}
AKD~\cite{tao2022dam} is the mean distance between confident ViTPose~\cite{xu2022vitpose} keypoints in the rendered and real frames, Motion Fidelity~\cite{yatim2024spacetime} compares CoTracker3~\cite{karaev2025cotracker3} tracks, and t-LPIPS, a flow-warped tLP~\cite{chu2020tecogan}, compares perceptual change on the person's crop.
All three score the same ticks, frame pairs and 60-tick segments for every method.

\subsection{Main Results}
\label{sec:supp-results}

\begin{figure*}[t]%
  \centering
  \includegraphics[width=\linewidth]{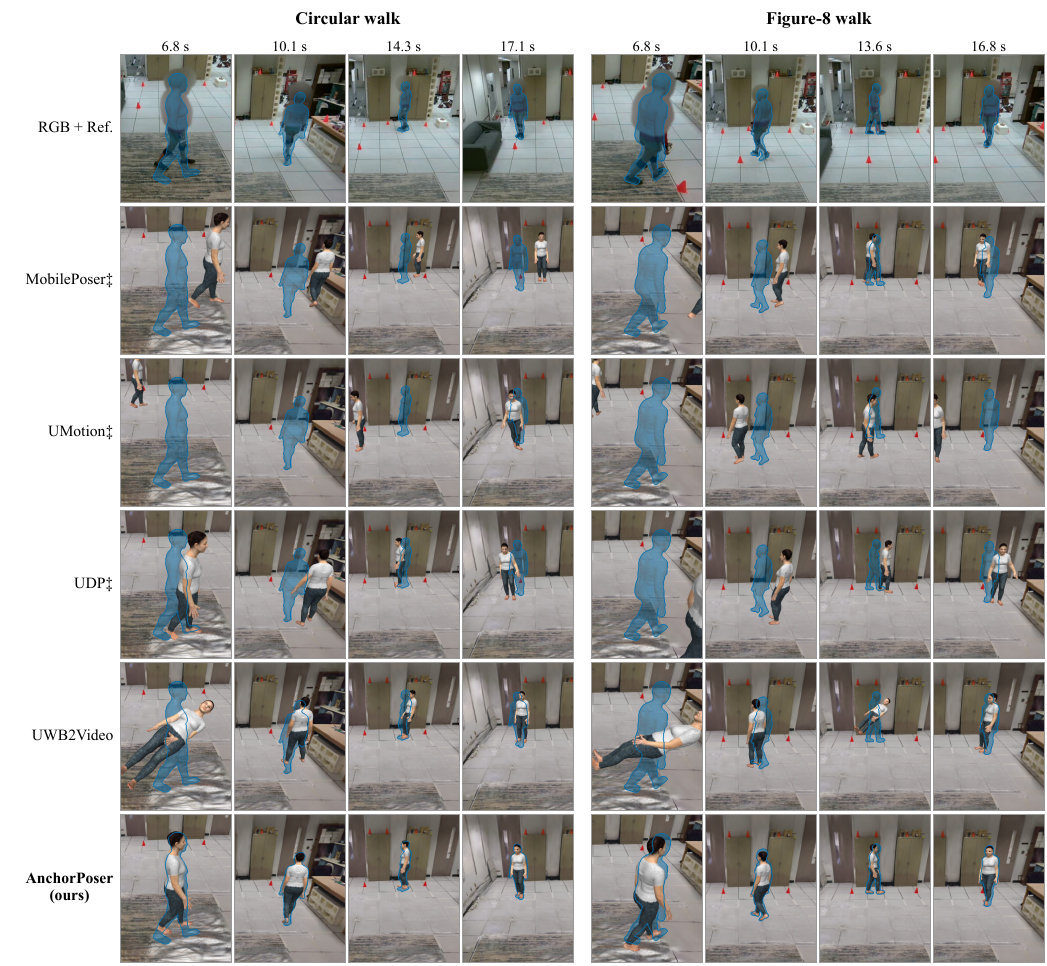}
  \caption{Qualitative results: a circular walk (left) and a \mbox{figure-8} walk (right). Top row: the camera frame with the reference in blue. Other rows: each method's render, with the reference outlined in blue; where an avatar fills the outline, it matches the person, and an outline alone means the avatar is outside the crop. Columns share one tick and crop. UWB2Video and ours place the body in the room; $\ddagger$: no room position, shifted to the reference's start and onto the floor for display.}
  \label{fig:supp-qual-walk}
\end{figure*}
\begin{figure*}[t]%
  \centering
  \includegraphics[width=\linewidth]{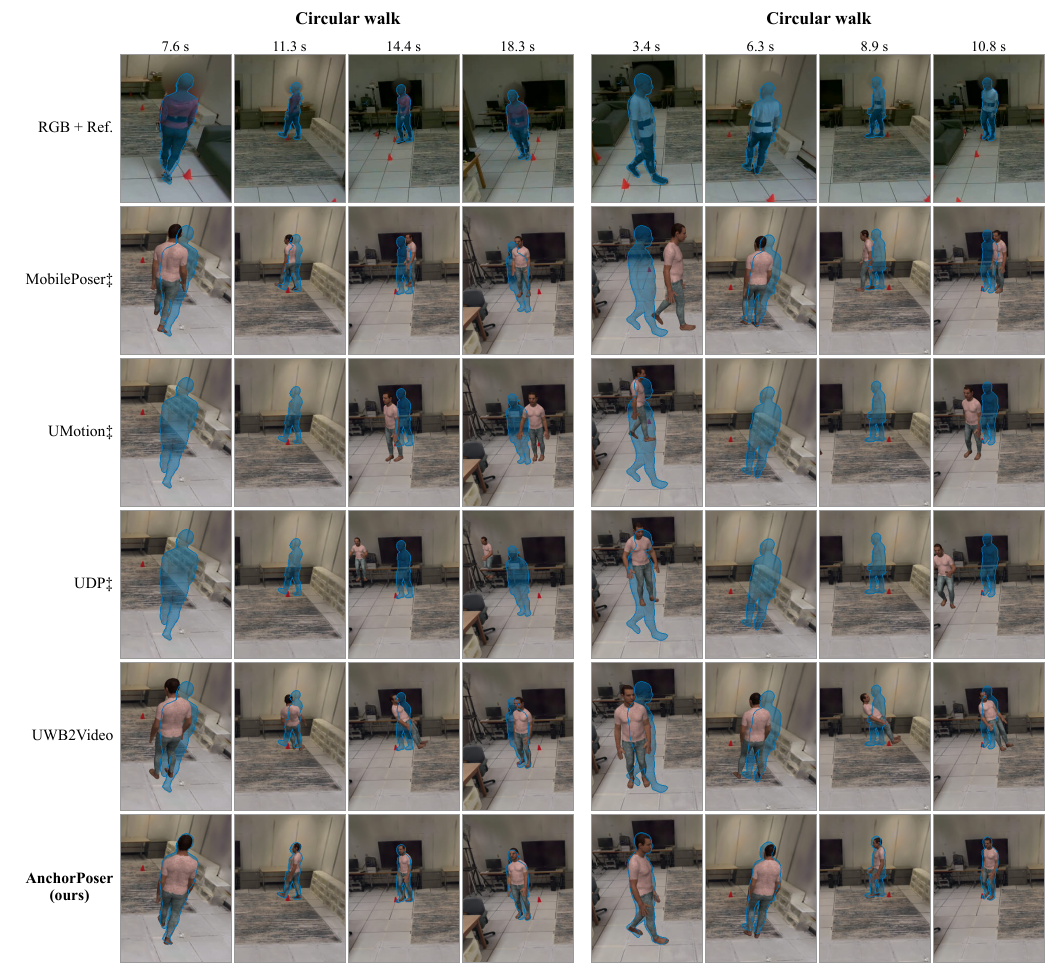}
  \caption{Qualitative results: two circular walks. Top row: the camera frame with the reference in blue. Other rows: each method's render, with the reference outlined in blue; where an avatar fills the outline, it matches the person, and an outline alone means the avatar is outside the crop. Columns share one tick and crop. UWB2Video and ours place the body in the room; $\ddagger$: no room position, shifted to the reference's start and onto the floor for display.}
  \label{fig:supp-qual-m1}
\end{figure*}
\begin{figure*}[t]%
  \centering
  \includegraphics[width=\linewidth]{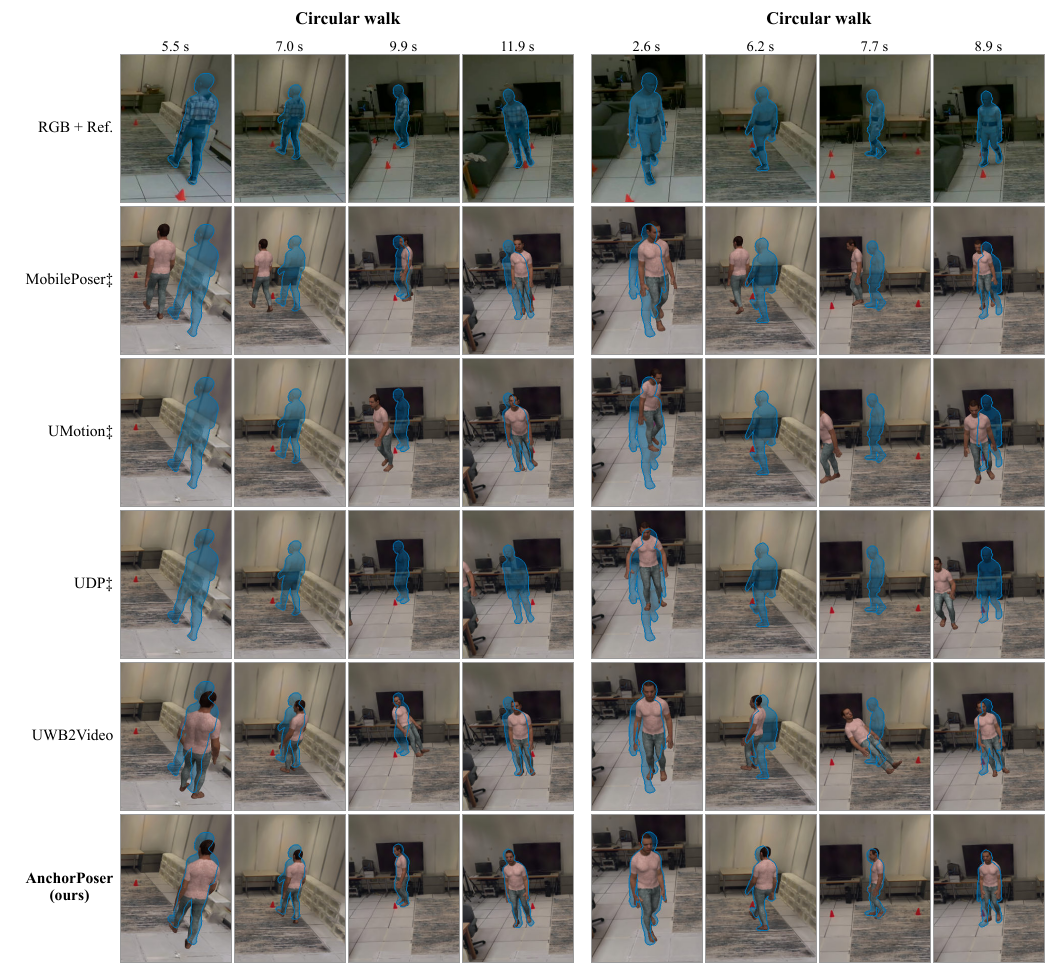}
  \caption{Qualitative results: two circular walks. Top row: the camera frame with the reference in blue. Other rows: each method's render, with the reference outlined in blue; where an avatar fills the outline, it matches the person, and an outline alone means the avatar is outside the crop. Columns share one tick and crop. UWB2Video and ours place the body in the room; $\ddagger$: no room position, shifted to the reference's start and onto the floor for display.}
  \label{fig:supp-qual-m2}
\end{figure*}
\begin{figure*}[t]%
  \centering
  \includegraphics[width=\linewidth]{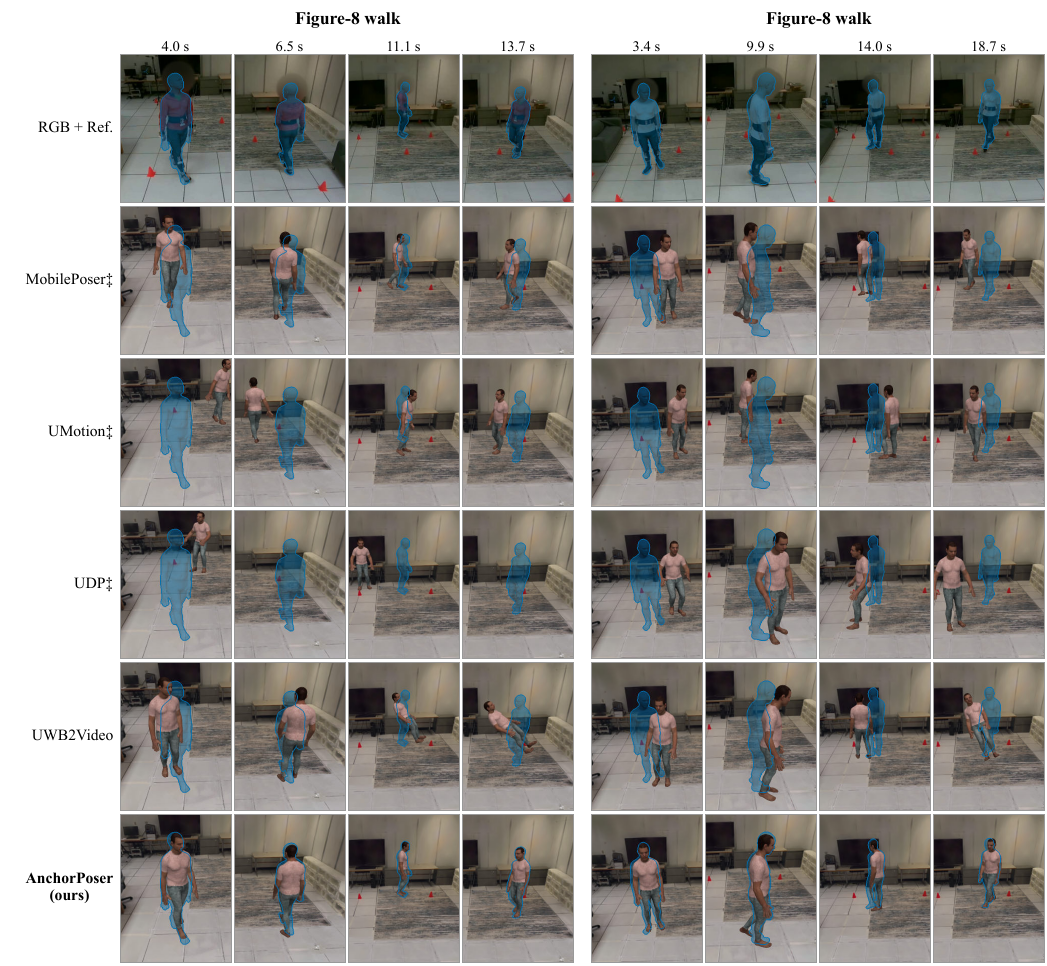}
  \caption{Qualitative results: two \mbox{figure-8} walks. Top row: the camera frame with the reference in blue. Other rows: each method's render, with the reference outlined in blue; where an avatar fills the outline, it matches the person, and an outline alone means the avatar is outside the crop. Columns share one tick and crop. UWB2Video and ours place the body in the room; $\ddagger$: no room position, shifted to the reference's start and onto the floor for display.}
  \label{fig:supp-qual-m3}
\end{figure*}
\begin{figure*}[t]%
  \centering
  \includegraphics[width=\linewidth]{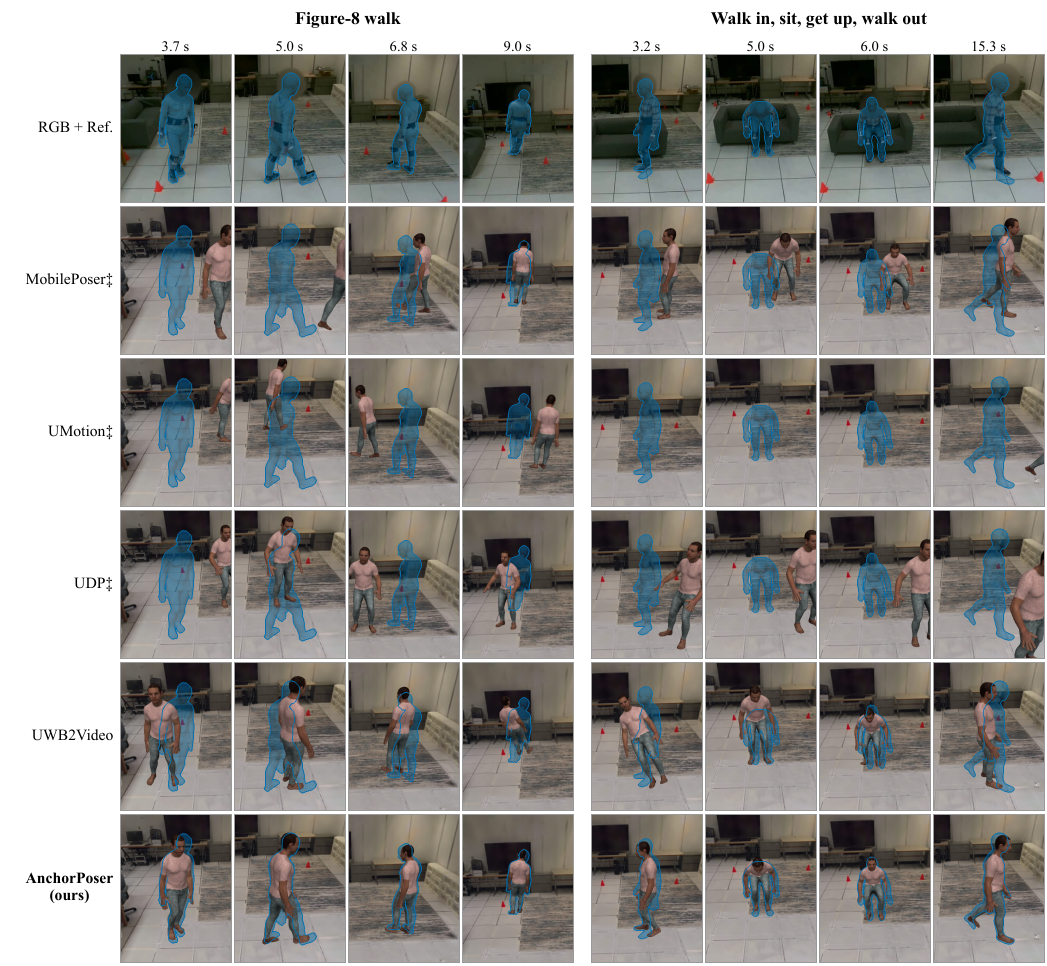}
  \caption{Qualitative results: a \mbox{figure-8} walk (left) and a walk in, sit, get up and walk out (right). Top row: the camera frame with the reference in blue. Other rows: each method's render, with the reference outlined in blue; where an avatar fills the outline, it matches the person, and an outline alone means the avatar is outside the crop. Columns share one tick and crop. UWB2Video and ours place the body in the room; $\ddagger$: no room position, shifted to the reference's start and onto the floor for display. The rendered room has no sofa, so avatars sit on empty space.}
  \label{fig:supp-qual-m4}
\end{figure*}
\begin{figure*}[t]%
  \centering
  \includegraphics[width=\linewidth]{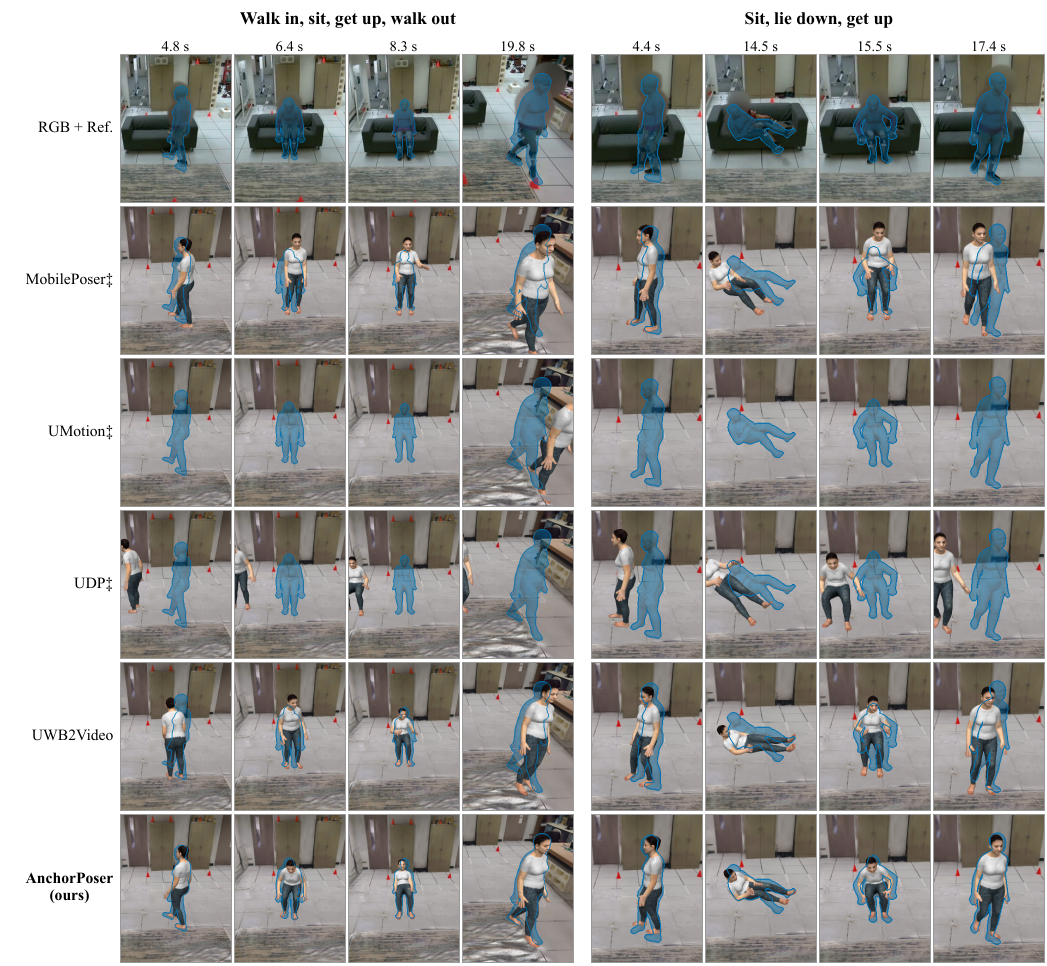}
  \caption{Qualitative results: a walk in, sit, get up and walk out (left) and a sit, lie down and get up (right). Top row: the camera frame with the reference in blue. Other rows: each method's render, with the reference outlined in blue; where an avatar fills the outline, it matches the person, and an outline alone means the avatar is outside the crop. Columns share one tick and crop. UWB2Video and ours place the body in the room; $\ddagger$: no room position, shifted to the reference's start and onto the floor for display. The rendered room has no sofa, so avatars sit on empty space.}
  \label{fig:supp-qual-rest}
\end{figure*}
\begin{figure*}[t]%
  \centering
  \includegraphics[width=\linewidth]{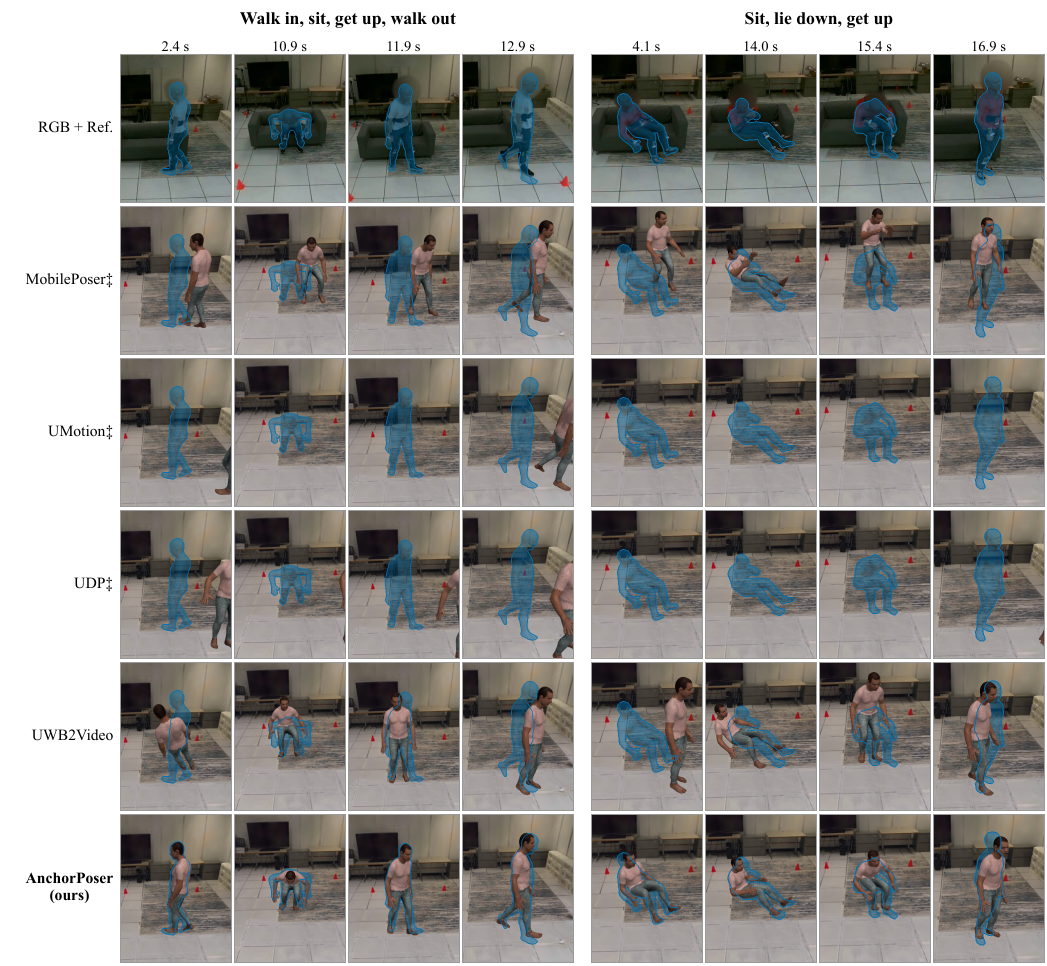}
  \caption{Qualitative results: a walk in, sit, get up and walk out (left) and a sit, lie down and get up (right). Top row: the camera frame with the reference in blue. Other rows: each method's render, with the reference outlined in blue; where an avatar fills the outline, it matches the person, and an outline alone means the avatar is outside the crop. Columns share one tick and crop. UWB2Video and ours place the body in the room; $\ddagger$: no room position, shifted to the reference's start and onto the floor for display. The rendered room has no sofa, so avatars sit on empty space.}
  \label{fig:supp-qual-t1}
\end{figure*}
\begin{figure*}[t]%
  \centering
  \includegraphics[width=\linewidth]{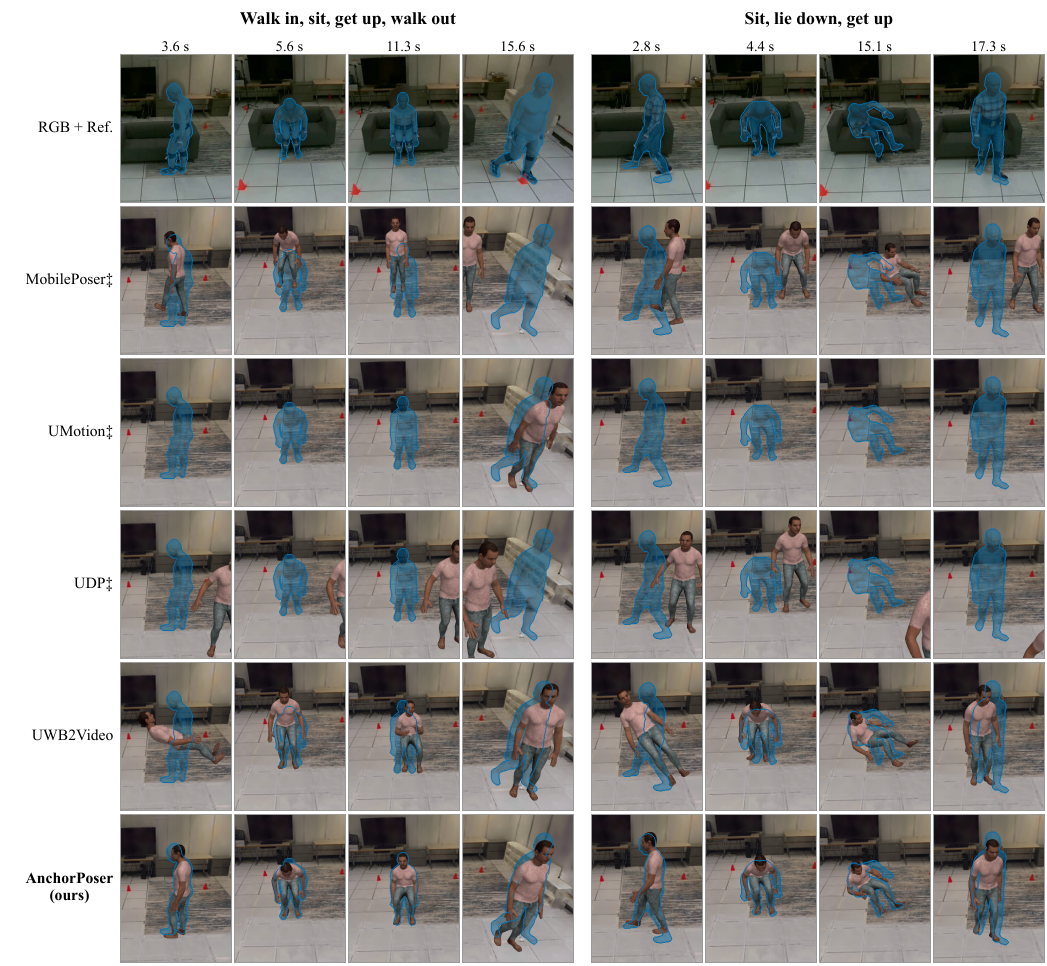}
  \caption{Qualitative results: a walk in, sit, get up and walk out (left) and a sit, lie down and get up (right). Top row: the camera frame with the reference in blue. Other rows: each method's render, with the reference outlined in blue; where an avatar fills the outline, it matches the person, and an outline alone means the avatar is outside the crop. Columns share one tick and crop. UWB2Video and ours place the body in the room; $\ddagger$: no room position, shifted to the reference's start and onto the floor for display. The rendered room has no sofa, so avatars sit on empty space.}
  \label{fig:supp-qual-t2}
\end{figure*}
\begin{figure*}[t]%
  \centering
  \includegraphics[width=\linewidth]{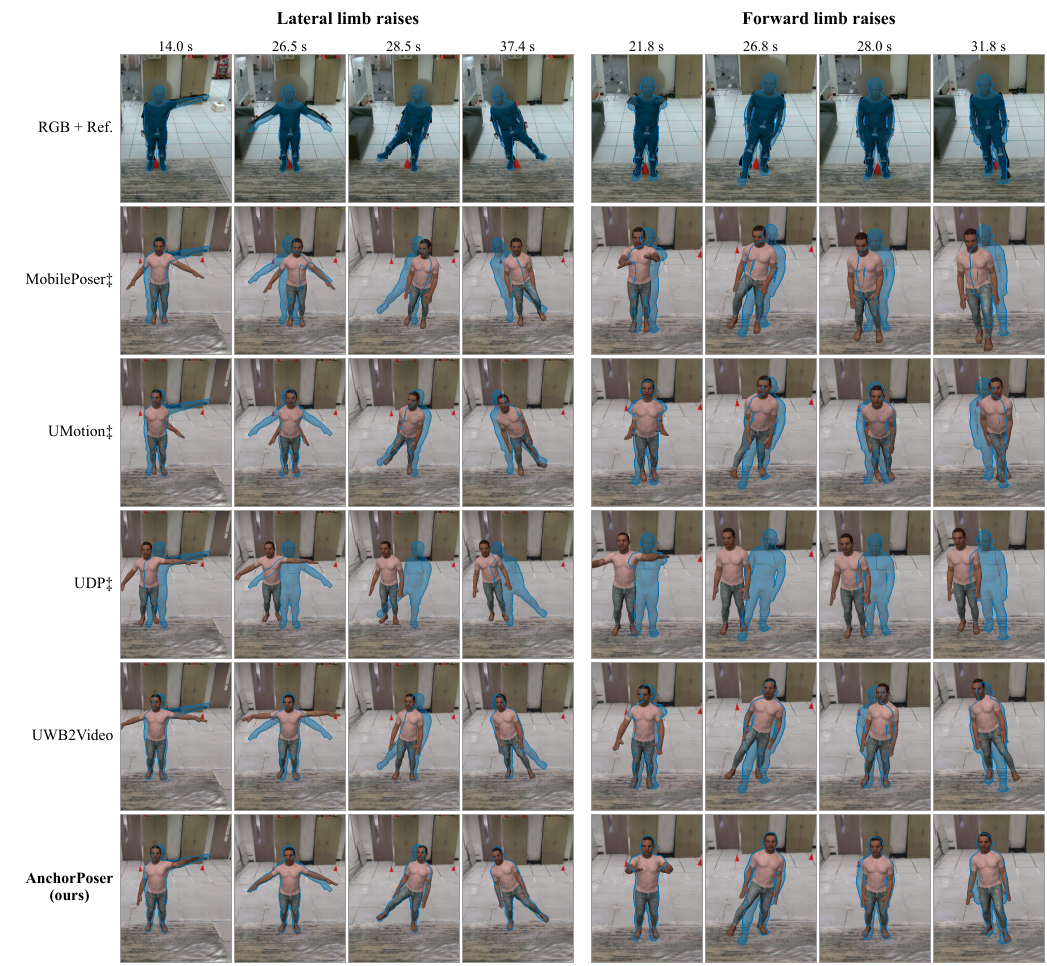}
  \caption{Qualitative results: lateral (left) and forward (right) limb raises. Top row: the camera frame with the reference in blue. Other rows: each method's render, with the reference outlined in blue; where an avatar fills the outline, it matches the person, and an outline alone means the avatar is outside the crop. Columns share one tick and crop. UWB2Video and ours place the body in the room; $\ddagger$: no room position, shifted to the reference's start and onto the floor for display.}
  \label{fig:supp-qual-limb-a}
\end{figure*}
\begin{figure*}[t]%
  \centering
  \includegraphics[width=\linewidth]{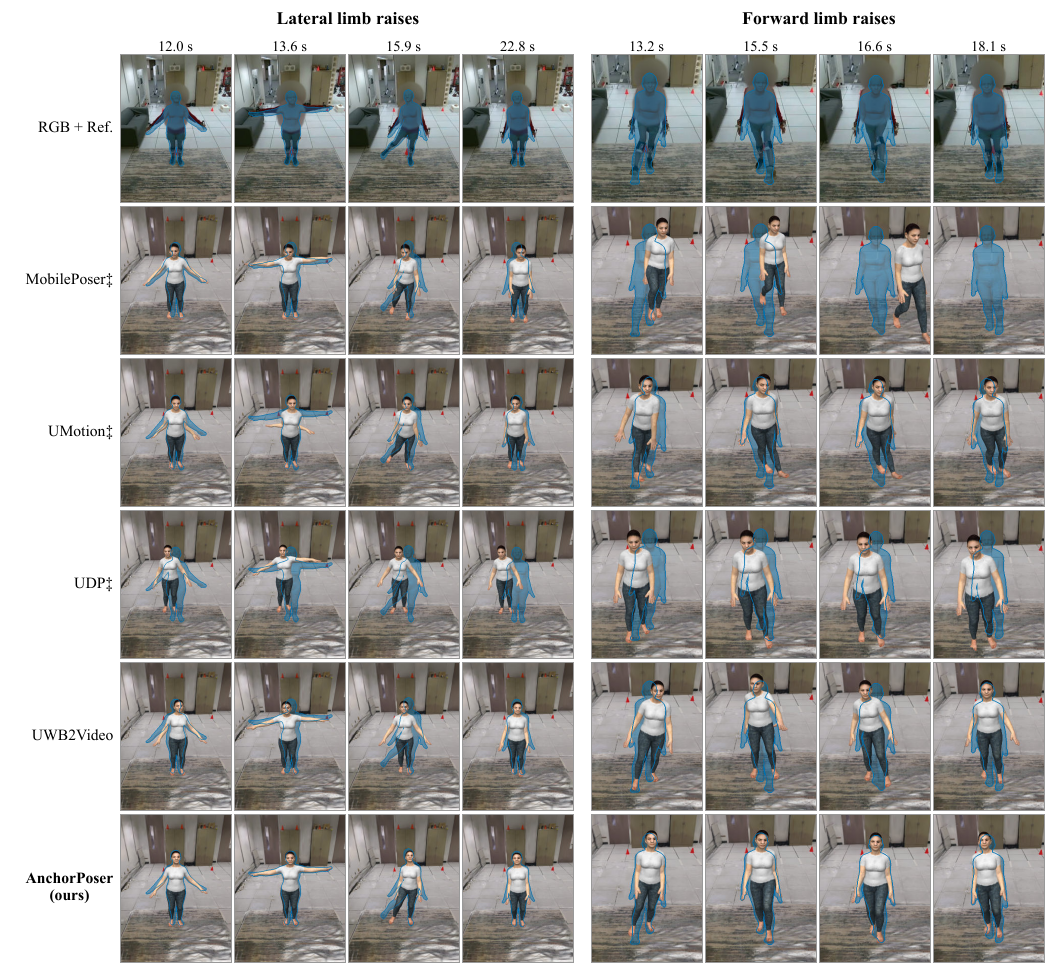}
  \caption{Qualitative results: a second pair of lateral (left) and forward (right) limb raises. Top row: the camera frame with the reference in blue. Other rows: each method's render, with the reference outlined in blue; where an avatar fills the outline, it matches the person, and an outline alone means the avatar is outside the crop. Columns share one tick and crop. UWB2Video and ours place the body in the room; $\ddagger$: no room position, shifted to the reference's start and onto the floor for display.}
  \label{fig:supp-qual-limb-b}
\end{figure*}
\begin{figure*}[t]%
  \centering
  \includegraphics[width=\linewidth]{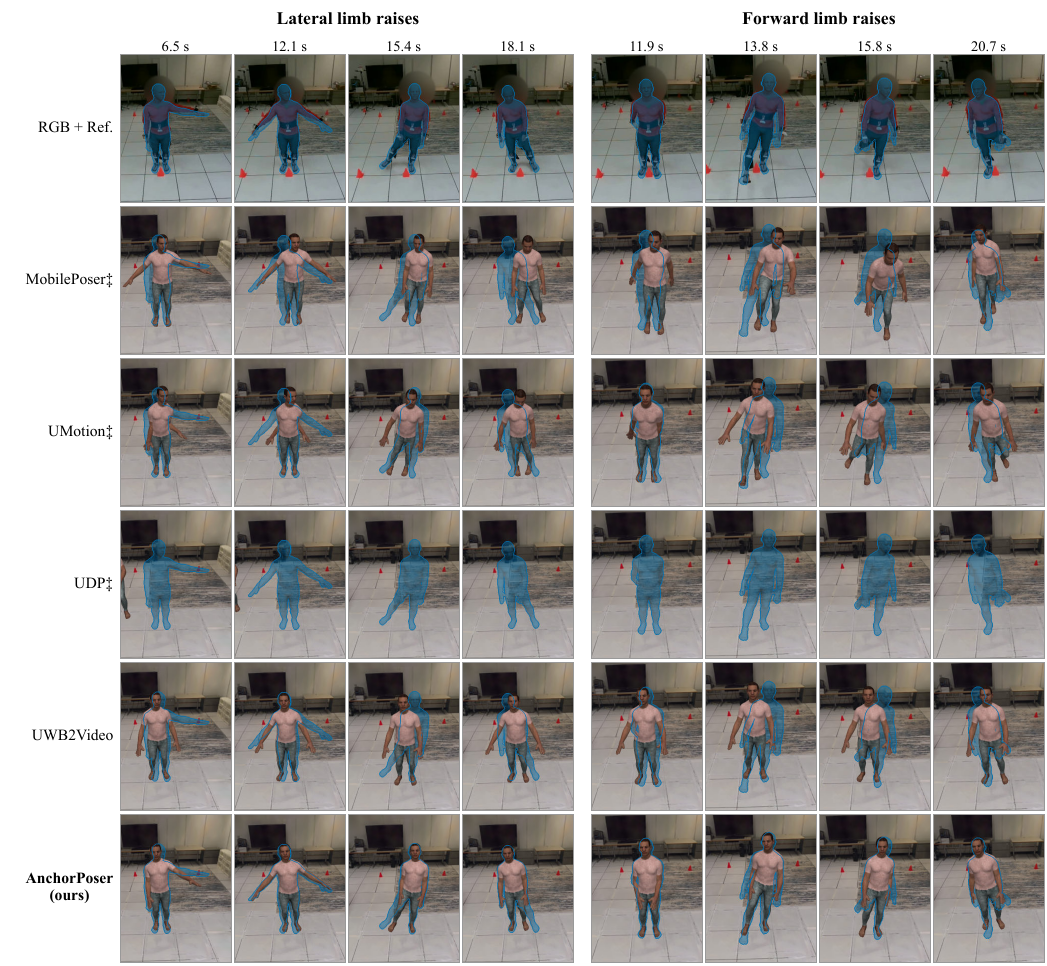}
  \caption{Qualitative results: a third pair of lateral (left) and forward (right) limb raises. Top row: the camera frame with the reference in blue. Other rows: each method's render, with the reference outlined in blue; where an avatar fills the outline, it matches the person, and an outline alone means the avatar is outside the crop. Columns share one tick and crop. UWB2Video and ours place the body in the room; $\ddagger$: no room position, shifted to the reference's start and onto the floor for display.}
  \label{fig:supp-qual-e1}
\end{figure*}
\begin{figure*}[t]%
  \centering
  \includegraphics[width=\linewidth]{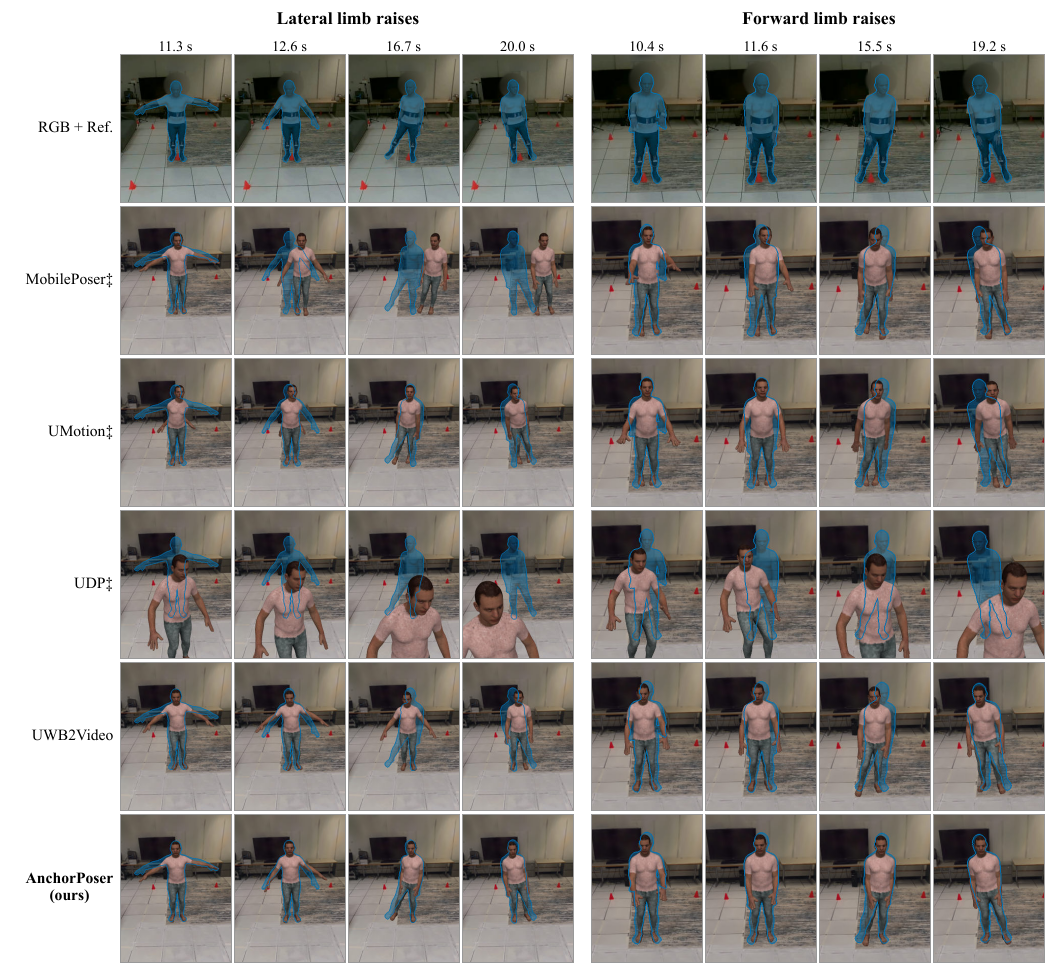}
  \caption{Qualitative results: a fourth pair of lateral (left) and forward (right) limb raises. Top row: the camera frame with the reference in blue. Other rows: each method's render, with the reference outlined in blue; where an avatar fills the outline, it matches the person, and an outline alone means the avatar is outside the crop. Columns share one tick and crop. UWB2Video and ours place the body in the room; $\ddagger$: no room position, shifted to the reference's start and onto the floor for display.}
  \label{fig:supp-qual-e2}
\end{figure*}
\begin{figure*}[t]%
  \centering
  \includegraphics[width=\linewidth]{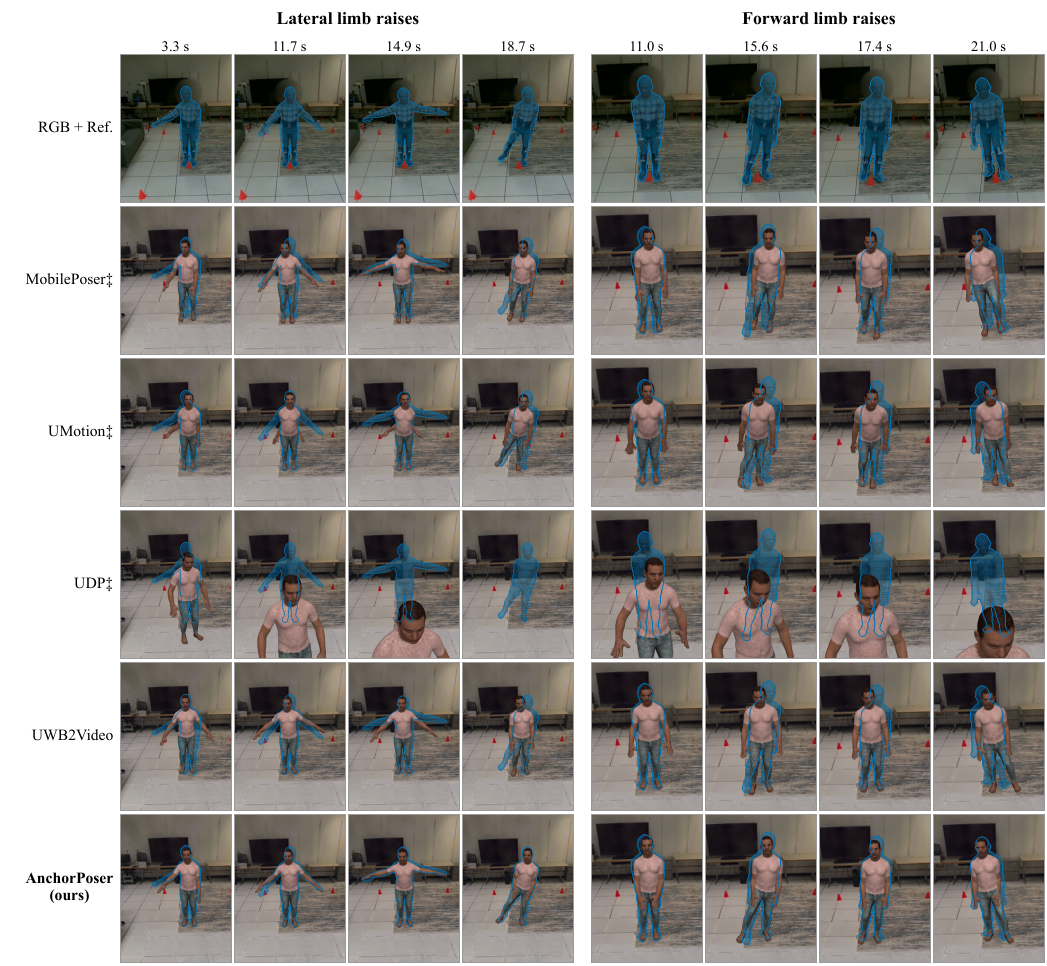}
  \caption{Qualitative results: a fifth pair of lateral (left) and forward (right) limb raises. Top row: the camera frame with the reference in blue. Other rows: each method's render, with the reference outlined in blue; where an avatar fills the outline, it matches the person, and an outline alone means the avatar is outside the crop. Columns share one tick and crop. UWB2Video and ours place the body in the room; $\ddagger$: no room position, shifted to the reference's start and onto the floor for display.}
  \label{fig:supp-qual-e3}
\end{figure*}
\begin{figure*}[t]%
  \centering
  \includegraphics[width=\linewidth]{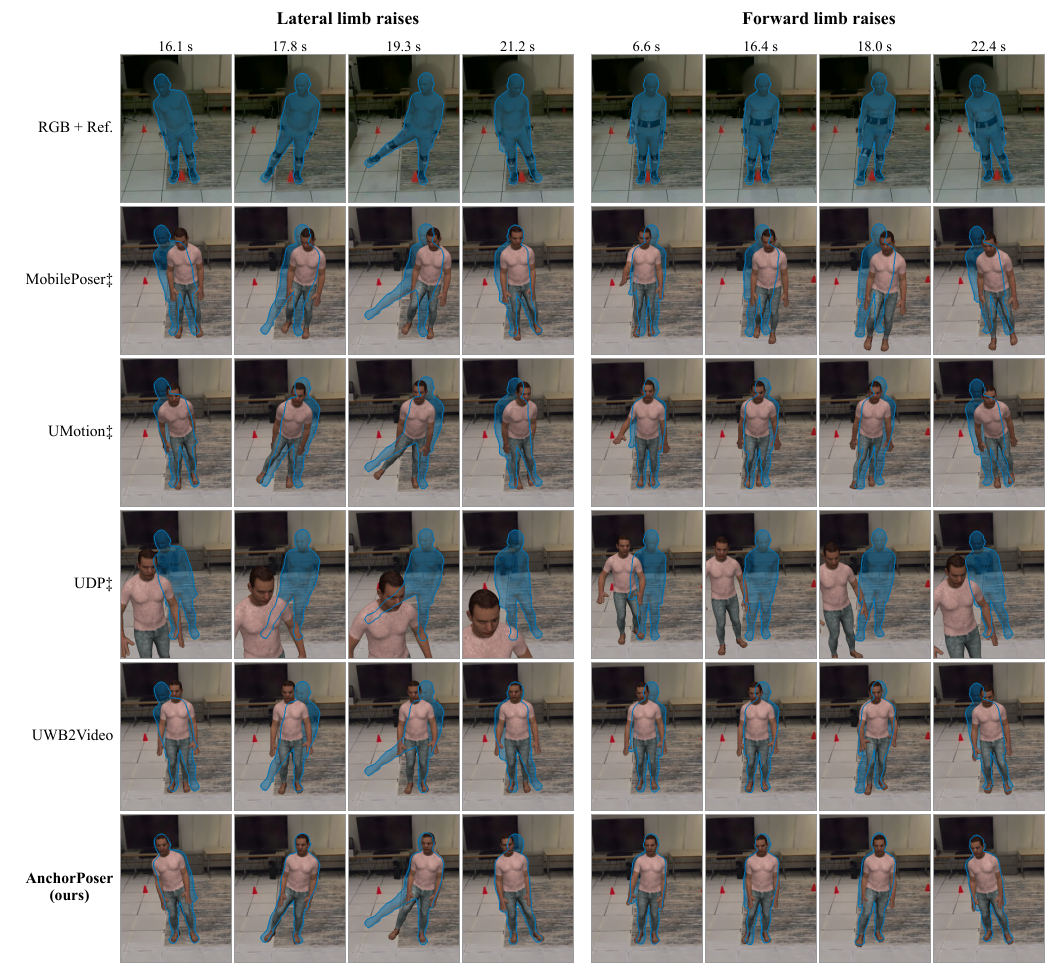}
  \caption{Qualitative results: a sixth pair of lateral (left) and forward (right) limb raises. Top row: the camera frame with the reference in blue. Other rows: each method's render, with the reference outlined in blue; where an avatar fills the outline, it matches the person, and an outline alone means the avatar is outside the crop. Columns share one tick and crop. UWB2Video and ours place the body in the room; $\ddagger$: no room position, shifted to the reference's start and onto the floor for display.}
  \label{fig:supp-qual-e4}
\end{figure*}
\begin{figure*}[t]%
  \centering
  \includegraphics[width=\linewidth]{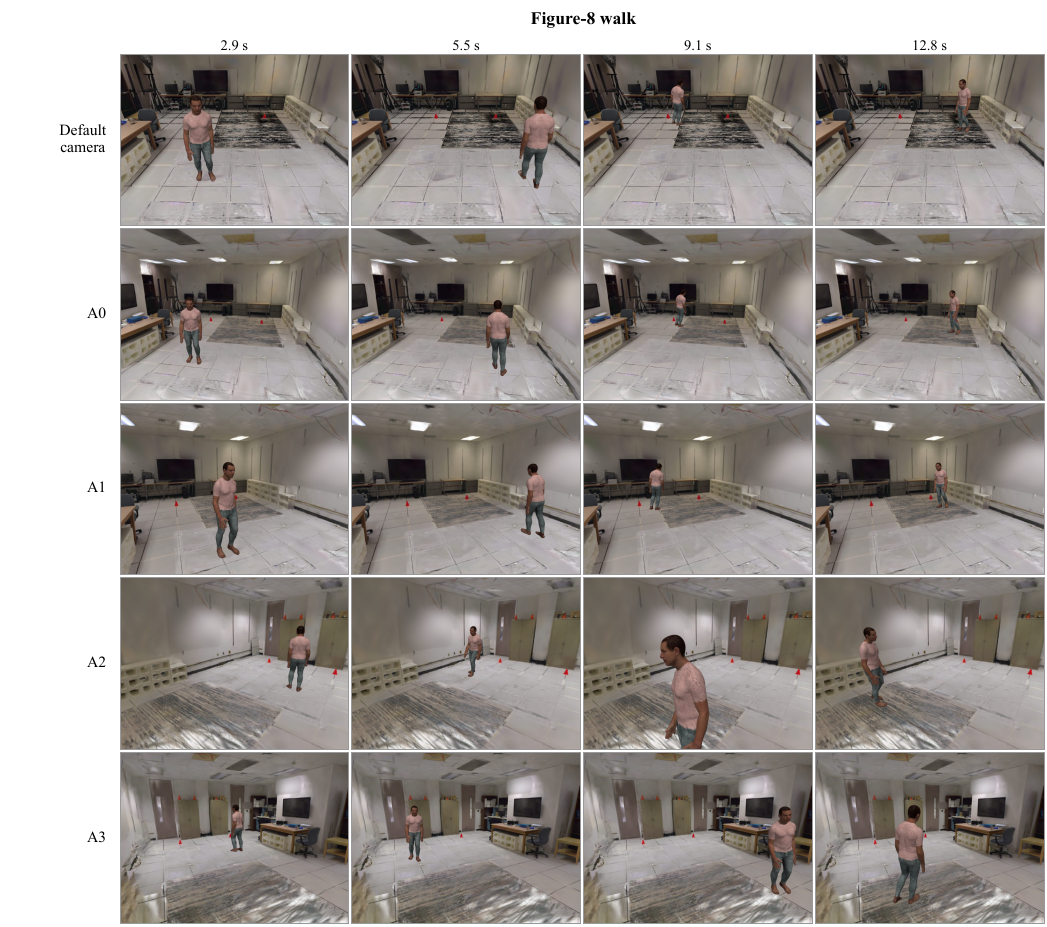}
  \caption{Viewpoints: the \mbox{figure-8} walk of \cref{fig:qualitative}. Rows: AnchorPoser's render from the session's default camera (top) and from a camera at each anchor A0--A3 of \cref{fig:supp-scene}, at heights of 2.13, 1.70, 1.77 and 1.70\,m, with A1 and A3 raised to eye level. Columns share one tick, the instants marked in \cref{fig:floor-walk}.}
  \label{fig:supp-viewpoints}
\end{figure*}

\paragraph{Zero-Shot Results.}
We test whether AnchorPoser works on datasets it was never trained on.
Each baseline runs from its released weights, and our poser is the network pretrained on AMASS (\cref{tab:zs}).
UWB2Video is left out, since it is trained from scratch on each dataset and so has no weights from other data to run.
Our poser has the lowest jitter, root error and Phys-Err on all four datasets and the lowest pose error on all three benchmarks.
On W2V it also has the lowest SIP, an MPJPE within 0.2\,cm of the best, and an AKD of 20.4\,px against 42--128\,px for the baselines.
Its root stays 16.7\,cm from the person, while every baseline's stays about 5\,m away.
As a result, our anchoring places the person even before the poser is trained on W2V.

\paragraph{Floor Contact.}
The \mbox{figure-8} walk of \cref{fig:qualitative} shows whether the body stays on the floor over time.
\Cref{fig:floor-ts} plots the height of the body's lowest vertex, the quantity behind penetration and floating in \cref{tab:w2v}.
Our body stays on the floor through every step, while UWB2Video, which estimates each frame on its own, floats up to 0.4\,m above it.
MobilePoser, UMotion and UDP, which have no position in the room, stand 0.9--1.1\,m below it throughout.
As a result, our avatar walks on the room's floor.

\paragraph{Placement.}
Seen from above in \cref{fig:traj-walk}, the same walk shows whether the root follows the person's path, as in the trajectory comparison of WHAM~\cite{shin2024wham}.
Our root path follows the reference \mbox{figure-8} through every turn, while UWB2Video stays near it but jumps from frame to frame.
Without a room position, MobilePoser traces smaller loops inside the person's, UDP drifts from the crossing of the \mbox{figure-8} to beyond its upper edge, and UMotion, which estimates no translation, stays at its start.
As a result, our avatar follows the person through the room.

\paragraph{VBench.}
Beyond accuracy, a render should look as good as the reference render.
We score every method's renders of the 30 W2V test sessions with VBench~\cite{huang2024vbench}, which needs no reference, leaving out the prompt-based dimensions, since our videos are not generated from prompts (\cref{tab:vbench}).
We also leave out dynamic degree, which marks none of the 30 reference renders as dynamic under a static camera.
Our render is the closest to the reference render overall, within 0.31 points on every score and 0.10 on average, against 0.23--0.52 for the baselines.
Each score averages over whole frames, which the shared room mostly fills, so a single score can match the reference by chance without the render matching its content.
A baseline can thus be the closest on one score, such as background consistency or imaging quality, while the gap over all six scores tracks how closely a render matches the reference.
As a result, the differences in \cref{tab:w2v-extra} come from pose and placement, while visual quality stays close to the reference.

\subsection{Ablation Studies}
\label{sec:supp-ablations}

\paragraph{Anchors.}
We test what the anchors add beyond the distances between tags that prior work uses.
We retrain the poser on the IMU and the tag-to-tag distances that UDP and UMotion receive, derived from the same anchor ranges, and start its root at the reference's first position.
Without the anchors, root error rises from 7.6 to 19.5\,cm, Phys-Err from 2.6 to 5.3\,cm and MPJPE from 6.1 to 7.0\,cm (\cref{tab:supp-ablation}).
As a result, the anchors place the body in the room, which distances between tags alone cannot.

\begin{table}[t]%
  \centering
  \caption{Further ablations on W2V, scored as in \cref{tab:ablation}. w/o anchors: IMU and tag-to-tag distances, root started at the reference's first position. w/o output filter: the same model, unfiltered. w/o pretraining: trained from random weights. Bold: full model.}
  \label{tab:supp-ablation}
  \footnotesize\setlength{\tabcolsep}{3pt}%
  \begin{tabular*}{\linewidth}{@{\extracolsep{\fill}}lrrrrr@{}}
  \toprule
  Ablation & MPJPE$\downarrow$ & SIP$\downarrow$ & Jitter$\downarrow$ & Root$\downarrow$ & Phys-Err$\downarrow$ \\
   & (cm) & ($^\circ$) & (km/s$^3$) & (cm) & (cm) \\
  \midrule
  w/o anchors & 7.0 & 14.0 & 0.05 & 19.5 & 5.3 \\
  w/o output filter & 6.0 & 12.0 & 0.13 & 7.3 & 3.0 \\
  w/o pretraining & 6.1 & 12.1 & 0.04 & 7.8 & 3.0 \\
  \textbf{Ours (full)} & \textbf{6.1} & \textbf{12.2} & \textbf{0.04} & \textbf{7.6} & \textbf{2.6} \\
  \bottomrule
  \end{tabular*}
\end{table}

\paragraph{Output Filter.}
To isolate the output filter, we score the poser's predictions without it.
The filter lowers jitter from 0.13 to 0.04\,km/s$^3$ and Phys-Err from 3.0 to 2.6\,cm, with pose and root errors within 0.3\,cm (\cref{tab:supp-ablation}).
As a result, the filter smooths the motion and keeps the feet on the floor.

\paragraph{Pretraining.}
Training the poser from random weights with the same fine-tuning recipe isolates pretraining.
Pretraining on AMASS lowers root error from 7.8 to 7.6\,cm and Phys-Err from 3.0 to 2.6\,cm at the same MPJPE and jitter (\cref{tab:supp-ablation}).
As a result, pretraining improves placement and floor contact, while fine-tuning on W2V sets the pose accuracy.

\subsection{Qualitative Results}
\label{sec:supp-qualitative}
Together with \cref{fig:qualitative}, \crefrange{fig:supp-qual-walk}{fig:supp-qual-e4} show all 30 W2V test sessions in the same layout, grouped by activity.

\paragraph{Mobility.}
The ten walks show whether the body follows the person around the room.
\Cref{fig:supp-qual-walk} compares the methods on a circular and a \mbox{figure-8} walk, and \cref{fig:supp-qual-m1,fig:supp-qual-m2,fig:supp-qual-m3,fig:supp-qual-m4} on the other seven walks.
MobilePoser, UMotion and UDP have no room position, so they walk apart from the person, and UWB2Video tilts or falls over.
AnchorPoser stays within the reference outline in every column, through every turn.
As a result, only AnchorPoser's video shows the person where they walk.

\paragraph{Transfers.}
Sitting on a sofa and getting up again show whether the body follows a change of posture.
\Cref{fig:supp-qual-rest} compares the methods on a walk in, sit, get up and walk out and on a sit, lie down and get up.
\Cref{fig:supp-qual-m4,fig:supp-qual-t1,fig:supp-qual-t2} show the other five sessions.
The room scene holds no sofa, so every avatar sits and lies on empty space, and the comparison covers the body's position and pose.
MobilePoser, UMotion and UDP stay standing, or sit and lie apart from the person, and UWB2Video often sits or lies off the outline.
AnchorPoser sits and lies within the reference outline in every column.
As a result, only AnchorPoser's video shows the person sitting and lying where they are.

\paragraph{Exercises.}
Range-of-motion exercises show whether the body follows the person's limbs.
\Cref{fig:supp-qual-limb-a,fig:supp-qual-limb-b} compare the methods on lateral and forward limb raises in two sessions each, and \cref{fig:supp-qual-e1,fig:supp-qual-e2,fig:supp-qual-e3,fig:supp-qual-e4} on the other eight sessions.
The baselines often place the raised limb off the outline or stand apart from the person.
AnchorPoser raises the same arm or leg within the reference outline in every column.
As a result, AnchorPoser reproduces the person's limb motion along with their place in the room.

\paragraph{Viewpoints.}
Because the room and the avatar are 3D, the video is not tied to the session's camera.
\Cref{fig:supp-viewpoints} renders the \mbox{figure-8} walk of \cref{fig:qualitative} from that camera and from a camera at each of the four anchors.
The room keeps its layout from every view, and the avatar walks the same path.
As a result, the person can be watched from any viewpoint.